%% file: ICLR_final.tex
\documentclass{article}
\usepackage{iclr2027_conference,times}
\usepackage{wrapfig}
\usepackage{makecell}

\usepackage{booktabs}       
\usepackage{amsmath, amsthm, amssymb}
\usepackage{arydshln}
\usepackage{enumitem}
\usepackage{multirow}
\usepackage{graphicx}
\usepackage{tcolorbox}
\usepackage{titletoc}
\usepackage[table]{xcolor}         
\usepackage{hhline}
\newtheorem{theorem}{Theorem}

\theoremstyle{definition}

\theoremstyle{assumption}

\theoremstyle{remark}
\newtheorem{remark}{Remark}

\definecolor{virblue}{RGB}{219, 234, 254}  
\definecolor{virpink}{RGB}{248, 209, 215}  

\definecolor{revone}{HTML}{2C5E91}
\definecolor{revtwo}{HTML}{16765C}
\definecolor{revthree}{HTML}{7B3F88}

\usepackage{hyperref}
\usepackage{url}

\input{math_commands.tex}

\title{Infinite from finite: Recursive basis networks}

\author{Yuting He, Shuo Li \thanks{Corresponding Author (Email: shuol@cs.unc.edu)} \\
Department of Computer Science,\\
University of North Carolina at Chapel Hill, \\
Chapel Hill, NC 27599, USA
}

\iclrfinalcopy
\begin{document}

\maketitle

\begin{abstract}
Depth is a fundamental axis of neural scaling, yet deep neural networks typically obtain deeper computation by stacking more parameterized layers, tightly coupling functional depth to parameter depth. In this paper, we explore a new route to neural scaling, where functional depth grows through synthesis from a finite parameter reservoir.  We propose \textbf{Recursive Basis Networks (RBNs)}, which achieve \textit{dynamic functional synthesis} by recursively recomposing a shared basis dictionary through input-conditioned states. This enables RBNs to synthesize heterogeneous functional transformations without layer-specific parameters, turning depth into a runtime-controllable dimension while keeping the transformation parameter budget fixed. Therefore, RBNs transform parameter accumulation into functional composition, yielding a large compositional space from finite primitives. Across diverse approximation and representation-learning settings, RBNs demonstrate the effectiveness of dynamic functional synthesis, with strong expressivity, parameter efficiency, and flexible depth scaling. These results establish it as a general principle for deriving expandable functional complexity from finite parameterization. Our code will be released on our \href{https://github.com/YutingHe-list/pyRBN}{website}.
\end{abstract}

\section{Introduction}\label{sec:intro}
\begin{figure}
    \centering
    \includegraphics[width=\linewidth]{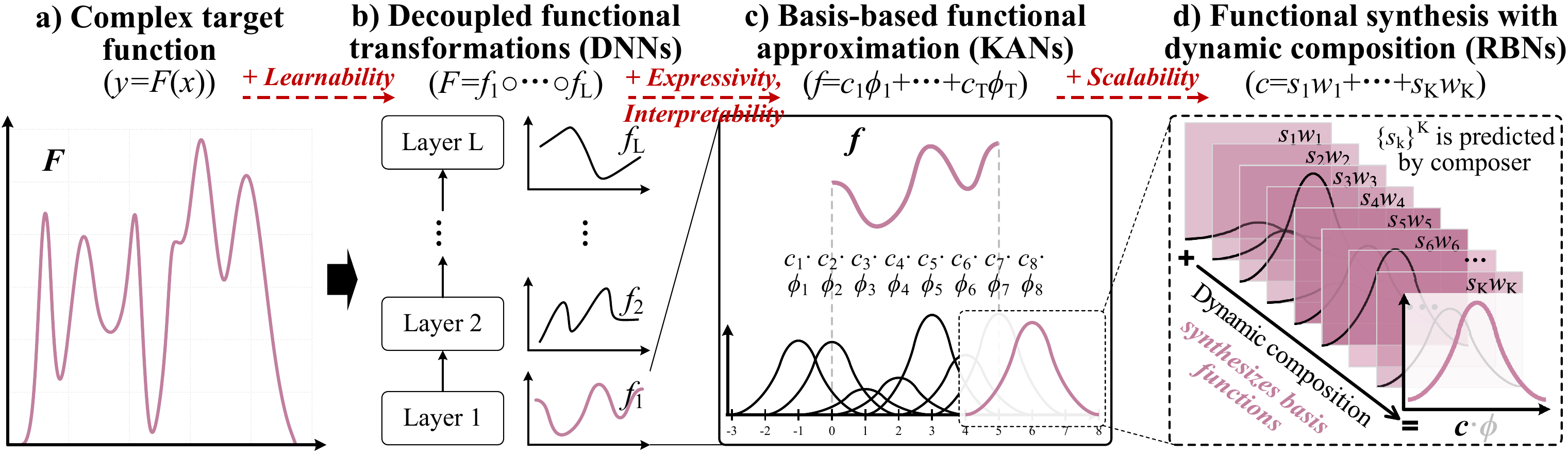}
    \caption{\textbf{From Static Parameter Stacking to Dynamic Functional Synthesis.} RBNs build upon historical milestones to empower DNNs with an expandable functional space, where representation power scales independently of the parameter budget. a) The target: a complex function. b) DNNs factorize complexity into a stack of parameter layers coupling functional depth with parameter inflation. c) KANs improve expressivity and interpretability with learnable basis functions, but remain constrained by static parameter stacking. d) In RBN, each basis function is dynamically synthesized from candidate profiles in a shared dictionary. This compositionality, from candidates to bases and bases to functions, unlocks a large functional space from a finite shared parameter dictionary.}
    \label{fig:intro}
    \vspace{-0.5cm}
\end{figure}

The representation capacity of deep neural networks (DNNs) is tied to their functional depth. Theoretically, successive heterogeneous functional transformations expand the complexity of the representable function space with depth \citep{montufar2014number,raghu2017expressive}, a principle borne out by the empirical success of deep architectures such as ResNets and Transformers \citep{he2016deep,vaswani2017attention}. However, in such layer-stacked architectures, this principle induces a structural coupling between functional transformations (\textit{functional depth}) and allocated parameter layers (\textit{parameter depth}). Each additional heterogeneous transformation is instantiated by an additional set of layer-specific parameters, binding functional depth to a parameter budget fixed at training time \citep{cybenko1989approximation,pinkus1999approximation}. As a result, the model is incapable of executing a chain deeper than its instantiated layer count (Fig.\ref{fig:intro}a-b, \textbf{finite from finite}). This constraint becomes particularly pronounced in foundation models, where task complexity varies widely while pre-trained parameters remain fixed  \citep{kaplan2020scaling, bommasani2021opportunities}. In contrast, human cognition and linguistics rely on the principle of ``discrete infinity'', allowing for the generation of an infinite variety of concepts from a finite set of primitives \citep{humboldt1988language,chomsky2002syntactic,hauser2002faculty} (\textbf{infinite from finite}). This motivates a question: \textit{can heterogeneous functional depth be decoupled from parameter depth, enabling an expandable representable function space from finite parameters?}

Function approximation theory establishes that complex nonlinear functions can be decomposed into a set of basis functions \citep{pinkus1999approximation,kolmogorov1963representation}. This theory has historically been operationalized by Radial Basis Networks \citep{park1991universal} and has recently been revitalized by Kolmogorov-Arnold Networks (KANs) \citep{liukan}, yielding an implication: the network's representation capacity (nonlinear function) is able to be driven by the compositional formulation of bases (Fig.\ref{fig:intro}c). Therefore, the stacking of parameters to construct functional transformations can be reformulated as the dynamic compositions of basis functions at each step, echoing the principle of ``discrete infinity'' by synthesizing infinite functional variations from finite components. Specifically, if a network maintains a dictionary of basis functions, although the parameter budget is fixed, it will synthesize distinct functions at each step via the dynamic composition of bases in the dictionary \citep{fedus2022switch,chen2022towards} (Fig.\ref{fig:intro}d). By applying this recursively, the compositional paradigm executes chains of variable length, enabling functional depth to scale independently of parameter depth and deriving vast complexity from a finite set of basis functions.

In this paper, we propose the \textbf{Recursive Basis Networks (RBNs)}, a neural architecture that operationalizes this principal paradigm by replacing the one-to-one mapping of functional depth to parameter depth with a shared basis dictionary that is dynamically composed to synthesize functions at each transformation step. RBN consists of three components: \textbf{1)} \textit{Learnable Basis Dictionary} maintains a set of basis functions and their learnable coefficients, decoupling the parameter budget from the complexity of individual functional transformations dynamically. \textbf{2)} \textit{Dynamic Composer}  composes bases from the basis dictionary at each step to synthesize distinct functions via predicting input-conditioned compositional states. \textbf{3)} \textit{Recursive Depth Unrolling} applies this compositional mechanism iteratively over a variable number of steps using shared parameters, such that functional depth scales with the unrolling steps rather than the allocated parameter layers.

RBN accesses an expandable function space within a fixed parameter budget, enabling scalable expressivity beyond foundational paradigms. Basis-based approaches such as KANs \citep{liukan} improve single-layer approximation and interpretability through basis functions, but remain constrained within layer-specific parameterization. Conditional-computation methods, like Mixture-of-Experts (MoE) \citep{fedus2022switch,chen2022towards,cai2025survey}, utilize input-dependent parameterization or routing to improve dynamic adaptability, yet operate within statically instantiated architectures. Recursive or weight-shared models such as RNNs \citep{sherstinsky2020fundamentals} and Universal Transformers \citep{dehghaniuniversal} decouple execution depth from parameter count by reusing the same parameterized transformation across recursive steps, limiting the diversity of functional mappings \citep{bai2019deep,pascanu2013difficulty}. \textbf{In contrast}, RBN synthesizes distinct functional transformations at each recursive step through input-conditioned composition over a shared basis
dictionary, enabling heterogeneous transformations without introducing layer-specific parameters. This yields a new capability, \textit{dynamic functional synthesis}, where distinct transformations are achieved across steps, evolving representations within a fixed parameter budget.

This paper formulates a neural architecture that enables functional depth scaling independently of parameter depth, providing an expandable representable function space in DNNs. Our contributions are threefold: \textbf{(1)} We formulate a compositional paradigm in which complex transformations are constructed through the composition of basis functions, preserving the expressivity of basis-based approaches while enabling dynamic functional synthesis. \textbf{2)} We propose Recursive Basis Networks (RBNs) as a constructive realization, synergizing a basis dictionary with a composer within a recursive depth unrolling architecture, achieving scalable depth under a fixed parameter budget. \textbf{3)} Our empirical evidence across function approximation, foundation model pre-training, and diverse ablation and analysis demonstrates RBN's strong expressivity and competitive representation versatility.

\section{Recursive Basis Networks (RBNs)}
\label{sec:RBNs}
RBNs enable function synthesis, decoupling functional depth from the parameter budget. For clarity, we formulate in a scalar form and omit width $N$, which is extended channel-wise when instantiating.

\subsection{Theoretical Foundations of Functional Synthesis}\label{sec:theory}
\textbf{Functional Decomposition in Deep Neural Networks}
The representational capacity of DNNs can be characterized by decomposing a complex target function $F:\mathcal{X}\rightarrow\mathcal{Y}$ along two dimensions, i.e., \textit{functional depth} and \textit{basis expansion}. A complex function $F$ is factorized into a sequence of $L$ discrete transformations $\{f_1,\dots,f_L\}$ where functional depth distributes the overall complexity across multiple functional transformation steps \citep{montufar2014number,raghu2017expressive}. Approximation theory \citep{pinkus1999approximation,kolmogorov1963representation} indicates that any nonlinear function within a compact domain can be represented as a linear composition of basis functions. Therefore, each functional transformation $f_l$ is further decomposable into a set of basis functions like KANs \citep{liukan}. Formally, let $\{\phi_1,\dots,\phi_T\}$ denote a basis set, each transformation $f_l$ is able to be synthesized by these bases and the overall DNN mapping $F$ will be formulated as:
\begin{equation}\label{equ:network}
    \begin{matrix}F = \overbrace{f_1 \circ f_{2} \circ \cdots \circ f_L}^{\text{functional depth}} \quad \text{with} \quad f_l=\overbrace{c_{l,1}\phi_1+c_{l,2}\phi_{2}+\cdots+c_{l,T}\phi_T}^{\text{basis expansion}},\end{matrix}
\end{equation}
where $c_{l,t}$ is a coefficient that determines the contribution of the $t$-th basis function at the $l$-th depth, ``$\circ$'' is the stacking of the transformation $f_l$. By defining a coefficient matrix $\mathbf{C}=\{c_{l,t}\}^{L,T} \in \mathbb{R}^{L \times T}$, where the $l$-th line $\mathbf{c}_l = [c_{l,1}, \dots, c_{l,T}]$ is the coefficient vector for $l$-th transformation, the mapping $F$ can be formalized as the basis-derived operators with the basis vector $\boldsymbol{\phi} = [\phi_1, \dots, \phi_T]^\top$: 
\begin{equation}
    F \sim \begin{bmatrix}
            c_{L,T} & c_{L,T-1} & \cdots & c_{L,1} \\
            c_{L-1,T} & c_{L-1,T-1} & \cdots & c_{L-1,1}\\
            \vdots & \vdots & \ddots & \vdots\\
            c_{1,T} & c_{1,T-1} & \cdots & c_{1,1}
            \end{bmatrix}
            \begin{bmatrix}
            \phi_T\\
            \phi_{T-1}\\
            \vdots\\
            \phi_{1}
            \end{bmatrix}.
\end{equation}
In this formulation, DNNs, especially for KANs, are able to instantiate $\mathbf{C}$ as a collection of static parameters, binding functional depth to the layer count. This imposes a one-to-one coupling between functional depth and parameter allocation, constraining the attainable representable function space to those realizable within a statically fixed parameter budget.

\textbf{Functional Synthesis via Composition}
The above formulation enables a transformative heuristic: instead of assigning a coefficient vector of the basis functions to each layer, all coefficients are pooled into a dictionary, from which entries are selected and composed to synthesize each transformation $f_l$. When each of the $T$ basis functions draws from one of $K$ candidate coefficient profiles, i.e., under top-1 composition, the number of discrete candidate transformations can grow up to $\mathcal{O}(K^T)$. More general top-$k$ composition further relaxes these discrete choices by continuously composing multiple candidate profiles. Therefore, RBN provides a combinatorially large compositional space that far exceeds the preset depth $L$. When $K^T \gg L$, the number of available candidate routing patterns is larger than the required recursive depth, allowing a fixed parameter budget to support an expandable family of transformations.

Formally, each coefficient $c_{l,t}$ is factorized as $c_{l,t} = \mathbf{w}_t^\top \mathbf{s}^l_t$, where $\mathbf{W}=\{\mathbf{w}_t=[w_{1,t},\cdots,w_{K,t}]\}^{T}_{t=1}\in\mathbb{R}^{K\times T}$ is the shared dictionary of $K$ candidate coefficient profiles independent of layers, and {\color{teal}$\mathbf{S}^l=\{\mathbf{s}^l_t=[s^l_{1,t},\cdots,s^l_{K,t}]\}^{T}_{t=1}, \mathbf{s}^l_t\in\Delta^{K}$} is the dynamic compositional states of coefficient profiles targeted for the $l$-th transformation layer $f_l$. The $\Delta^{K-1}$ is a Softmax normalization which constrains the $s^l_{k,t}\geq0$ and $\sum^{K}_{k=1}s^l_{k,t}=1$. Therefore, the overall mapping $F$ is able to be re-formulated as multiplications among the $\mathbf{W}$, $\mathbf{S}$, and $\boldsymbol{\phi}$:
\begin{equation}\label{equ:ours}
F \sim 
\begin{bmatrix}
\mathbf{w}_T^\top {\color{teal}\mathbf{s}^{L}_T} & \mathbf{w}_{T-1}^\top {\color{teal}\mathbf{s}^{L}_{T-1}} & \cdots & \mathbf{w}_1^\top {\color{teal}\mathbf{s}^{L}_1} \\
\mathbf{w}_T^\top {\color{teal}\mathbf{s}^{L-1}_T} & \mathbf{w}_{T-1}^\top {\color{teal}\mathbf{s}^{L-1}_{T-1}} & \cdots & \mathbf{w}_1^\top {\color{teal}\mathbf{s}^{L-1}_1} \\
\vdots & \vdots & \ddots & \vdots \\
\mathbf{w}_T^\top {\color{teal}\mathbf{s}^{1}_T} & \mathbf{w}_{T-1}^\top {\color{teal}\mathbf{s}^{1}_{T-1}} & \cdots & \mathbf{w}_1^\top {\color{teal}\mathbf{s}^{1}_1}
\end{bmatrix}
\begin{bmatrix}
\phi_T\\
\phi_{T-1}\\
\vdots\\
\phi_1
\end{bmatrix},
\mathbf{w}_t^\top {\color{teal}\mathbf{s}^{l}_t}=
\begin{bmatrix}
w_{K,t}\\w_{K-1,t}\\\vdots\\w_{1,t}
\end{bmatrix}^{\top}
{\color{teal}\begin{bmatrix}
s^l_{K,t}\\s^l_{K-1,t}\\\vdots\\s^l_{1,t}
\end{bmatrix}}.
\end{equation}
The dynamic compositional states $\mathbf{S}_l$ targeted for each layer $f_l$ are predicted by an input-conditioned lightweight network like MoEs \citep{cai2025survey}. This factorization decouples the network's representation capacity from its parameter constraints: the number of dictionary coefficients in this compact formulation is $O(T \times K)$ and is independent of the functional depth $L$. In practice, $L$ will become an additional input during inference to control the number of recursive steps. By recursively predicting new states $\mathbf{S}$, the network dynamically instantiates each layer's transformation from a compositional space with exponentially many discrete routing configurations, yielding what we term \textit{dynamic functional synthesis}.

\begin{theorem}[Approximation Error Decomposition of Dynamic Functional Synthesis]\label{theo:bound}
Let $\mathcal{F}$ be a target function space, and $F \in \mathcal{F}$ admit a depth-$L$ compositional representation as in Eq.\ref{equ:network}. Suppose each transformation is synthesized via a basis expansion $f_l = \sum_{t=1}^T c_{l,t} \phi_t$, where $\{\phi_t\}_{t=1}^T$ constitutes a basis set. The coefficients are dynamically composed from a shared parameter dictionary $\mathbf{W} \in \mathbb{R}^{K \times T}$ as $c_{l,t} = \mathbf{w}_t^\top \mathbf{s}^l_t$, with compositional states $\mathbf{s}^l_t \in \Delta^{K-1}$. Assume that the finite basis expansion incurs a truncation error $\mathcal{E}_{\mathrm{basis}}(T)$ and that the shared dictionary incurs a composition error $\mathcal{E}_{\mathrm{com}}(K)$. Under Lipschitz-continuous dependence of the composed mapping on its coefficients,
\begin{equation}
    \| F - F^{T,K}_{\mathrm{RBN}}\|_{\infty} \leq C_1\mathcal{E}_{\mathrm{basis}}(T) + C_2 \mathcal{E}_{\mathrm{com}}(K),
\end{equation}
where $C_1,C_2>0$ depend on the target function, basis functions, composition stability of the recursive mapping, and recursive depth $L$. 
\end{theorem}

\begin{remark}[Compositional Space of Functional Synthesis]\label{remark:comb}
The $\mathcal{O}(K^T)$ quantity characterizes the number of discrete candidate compositions underlying functional synthesis. Under top-1 composition, each of the $T$ basis functions independently selects one of $K$ candidate coefficient profiles, yielding up to $K^T$ discrete routing configurations. Therefore, $K^T \gg L$ provides a sufficient \emph{counting} condition for accommodating distinct routing patterns across an $L$-step composition. Top-$k$ composition further replaces each hard selection with a continuous mixture over the selected candidate profiles, providing a continuous relaxation of these discrete configurations.
\end{remark}

Theorem \ref{theo:bound} separates the approximation error into two sources \citep{boyd2004convex}: \textbf{1)} \textit{Basis Truncation Error ($C_1\mathcal{E}_{\mathrm{basis}}(T)$):} This reflects the capacity of the $T$ bases to approximate the required functional transformations. The behavior of $\mathcal{E}_{\mathrm{basis}}(T)$ with respect to $T$ depends on the approximation properties of the selected basis family and the regularity of the target transformations \citep{pinkus1999approximation,schumaker2007spline}. For degree-$p$ B-splines (we used), it converges at rate $\mathcal{O}(T^{-r})$ under the smoothness and knot regularity assumptions detailed in App.\ref{sec:app:proof}. \textbf{2)} \textit{Dictionary Composition Error ($C_2\mathcal{E}_{\mathrm{com}}(K)$):} This measures the residual incurred when the ideal coefficients are synthesized from the shared dictionary $W$ ~\citep{gray2002quantization}. Increasing the dictionary capacity $K$ can improve the coverage of the coefficient space and thereby reduce $\mathcal{E}_{\mathrm{com}}(K)$. This approximation property is distinct from the compositional space in Remark \ref{remark:comb}: $K^T$ characterizes the number of discrete candidate compositions available for functional synthesis, whereas $\mathcal{E}_{\mathrm{com}}(K)$ measures the accuracy with which the shared dictionary covers the coefficients required by the target transformations. These properties allow RBN to synthesize diverse transformations from a fixed parameter reservoir, shifting the expressivity bottleneck from parameter stacking to basis composition. We leave the proof and discussion in App.\ref{sec:app:proof}. 

\subsection{RBN \textit{for Dynamic Functional Synthesis}}\label{sec:RBN_arch}
\begin{figure}
    \centering
    \includegraphics[width=1\linewidth]{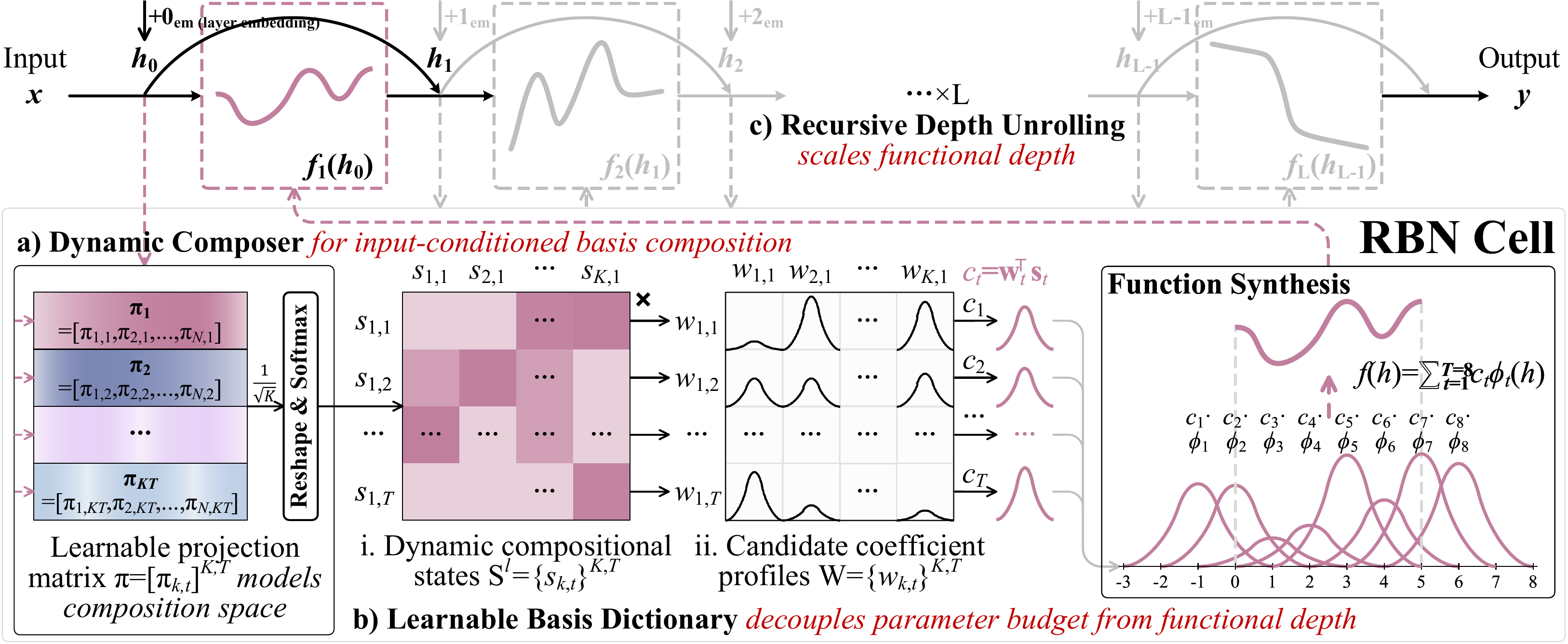}
    \caption{\textbf{Overview of our Recursive Basis Network (RBN) Architecture.} The RBN comprises three core components: \textbf{a)} a \textit{Dynamic Composer} that projects the hidden representation onto $T\times K$ directions via a learnable matrix $\pi\in\mathbb{R}^{N\times KT}$ to predict the dynamic compositional states $\mathbf{S}^{l}=\{s_{k,t}\}^{K,T}$; \textbf{b)} a \textit{Learnable Basis Dictionary} that maintains a shared set of candidate coefficient profiles $\mathbf{W}=\{w_{k,t}\}^{K,T}$, from which layer-specific coefficients $c_{t}=\mathbf{w}_{t}^{\top}\mathbf{s}_{t}$ are synthesized to assemble each functional transformation $f_{l}(\mathbf{h})=\sum^{T}_{t=1}c_{t}\phi_{t}(\mathbf{h})$ over parameterized B-spline bases; and \textbf{c)} a \textit{Recursive Depth Unrolling} mechanism that iteratively applies the RBN Cell (a and b) for $L$ steps via a residual stream, enabling parameter-free scaling of functional depth at inference time.}
    \label{fig:framework}
\end{figure}
Building upon the theoretical foundations of functional synthesis, we instantiate the \textbf{Recursive Basis Networks (RBNs)}. Our RBN architecture synergizes a basis dictionary with a dynamic composer within a recursive depth unrolling architecture, achieving scalable depth under a fixed parameter budget. As shown in Fig.\ref{fig:framework}, its powerful ability stems from three core components: 

\textbf{Dynamic Composer} explores the compositional space $\mathcal{O}(K^T)$ by predicting the dynamic compositional states $\mathbf{S}=\{\mathbf{s}_t=[s_{1,t},\cdots,s_{K,t}]\}^{T}_{t=1}, \mathbf{s}_t\in\Delta^{K-1}$ to synthesize each transformation $f$ (Fig.\ref{fig:framework}a). Analogous to the routing mechanism in MoE \citep{fedus2022switch}, it leverages a lightweight linear projection to dynamically assign input-conditioned weights to the shared basis dictionary. Formally, let $\pi \in \mathbb{R}^{N \times KT}$ be a learnable projection matrix, where $N$ is the input feature width. Given the input representation $\mathbf{h} \in \mathbb{R}^N$, the composer projects it onto $K \times T$ directions to obtain the raw routing logits $\mathbf{Z} = \mathbf{h}\pi \in \mathbb{R}^{KT}$. We then reshape these logits into a set of $T$ distinct vectors, yielding $\mathbf{Z}\in\mathbb{R}^{K\times T} = [\mathbf{z}_1, \dots, \mathbf{z}_T]$, where each $\mathbf{z}_t \in \mathbb{R}^K$ corresponds to the scores for the $K$ candidate profiles of the $t$-th basis function. To obtain the final compositional states, we apply a softmax independently over the $K$ candidate profiles for each basis function $t$:
\begin{equation}
\begin{matrix}\mathbf{s}_t = \sigma_{\text{softmax}}\left(\frac{\mathbf{z}_t}{\sqrt{K}}\right) \in \Delta^{K-1}, \quad \mathbf{Z} = \mathbf{h}\pi \in \mathbb{R}^{KT}=[\mathbf{z}_1, \dots, \mathbf{z}_T]\in\mathbb{R}^{K\times T}\end{matrix}.
\end{equation}
Here, $\mathbf{s}_t$ defines the normalized compositional weights over the $K$ candidate coefficient profiles of basis $t$. The factor $1/\sqrt{K}$ is fixed a priori in all experiments to normalize the aggregate routing-logit magnitude as $K$ varies and stabilize softmax routing, following the general scaling principle of scaled dot-product attention \citep{vaswani2017attention}. Unlike hypernetwork-style direct coefficient prediction \citep{ha2017hypernetworks}, the Dynamic Composer learns to combine reusable coefficients from the shared dictionary at each step, providing a structured parameterization for learning complex and heterogeneous functional transformations.

\textbf{Learnable Basis Dictionary} serves as the parameter reservoir for the entire network, operationalizing both the basis functions $\boldsymbol{\phi}$ and the dictionary of candidate coefficient profiles $\mathbf{W} \in \mathbb{R}^{K \times T}$ as indicated in Eq.\ref{equ:ours}. It decouples the network's parameter budget from its functional depth (Fig.\ref{fig:framework}b). \textbf{1)} \textit{For basis functions} $\phi_t(\cdot)$, they can be flexibly instantiated in various forms such as polynomials, radial basis functions (RBFs), splines, or neural basis functions. Following KANs \citep{liukan}, we adopt $T$ parameterized B-splines as the basis functions $\phi_t(\cdot)$, defined over a fixed grid. Each $\phi_t(\cdot)$ corresponds to a spline basis localized on the grid, providing strong nonlinear expressivity and interpretability. \textbf{2)} \textit{For candidate coefficient profiles} $\{w_{k,t}\}^{K,T}_{k=1,t=1}$, $K$ redundant coefficients corresponding to each basis are maintained in the shared dictionary $\mathbf{W}$, forming an overcomplete set to learn reusable functions prepared for compositions across depths. During training, $\mathbf{W}$ is learned across all recursive steps, forcing the emergence of functional patterns reused throughout the network. This component's parameter cost is bounded by $\mathcal{O}(K \times T)$ independent of depth $L$.

\textbf{Recursive Depth Unrolling} scales functional depth with a variable number of recursive steps (Fig.\ref{fig:framework}c). With the coefficients of the bases synthesized $c_{l,t} = \mathbf{w}_t^\top \mathbf{s}^l_t$, the transformation step $l$ is materialized as $f_l(\cdot) = \sum_{t=1}^T c_{l,t} \phi_t(\cdot)$. The architecture executes this via a recursive unrolling loop. To stabilize the forward trajectory and mitigate gradients associated with deep recursive systems \citep{pascanu2013difficulty}, we embed the synthesized function within a residual stream:
\begin{equation}\label{equ:rbn}
    \begin{matrix}
        \mathbf{h}^{l} = \mathbf{h}^{l-1} + f_l(\mathbf{h}^{l-1}+l_{\mathrm{em}}) = \mathbf{h}^{l-1} + \sum_{t=1}^T \left( \mathbf{w}_t^\top \mathbf{s}^l_t \right) \phi_t(\mathbf{h}^{l-1}+l_{\mathrm{em}}),
    \end{matrix}
\end{equation}
where $l_{\mathrm{em}}$ denotes the embedding of the recursive step $l$. The RBN cell is shared across all recursive steps: the Learnable Basis Dictionary $(W,\phi)$ and the Dynamic Composer $\pi$ are independent of the step index $l$. Consequently, increasing the unrolling depth $L$ does not instantiate additional transformation parameters, making $L$ a runtime-controllable dimension rather than a parameterized architectural depth. Therefore, an RBN trained at $L_{\mathrm{train}}$ can be evaluated at a deeper or shallower $L_{\mathrm{test}}$ without modifying the shared RBN parameters. 

\begin{remark}[Computation-Capacity Trade-off]\label{remark:tradeoff} RBN shifts the cost of increasing functional depth from parameter allocation to recursive computation. For a network with feature width $N$, basis size $T$, dictionary size $K$, and depth $L$, its parameter budget is $\mathcal{O}(N^2TK)$ and remains independent of $L$, while computation scales as $\mathcal{O}(BN^2TK\cdot L)$ for batch size $B$. In return, each recursive step can synthesize an input-conditioned transformation from the combinatorially large compositional space characterized in Remark~\ref{remark:comb}. Therefore, increasing $L$ does not require instantiating new parameterized layers, but instead repeatedly explores and recomposes a fixed parameter reservoir to realize heterogeneous functional transformations. This contrasts with layer-stacked MLPs \citep{lecun2015deep} and KANs \citep{liukan}, whose additional functional depth requires additional layer-specific parameters. The computational overhead can be reduced to $\mathcal{O}(BN^2Tk\cdot L)$ through top-$k$ ($k<K$) activation (App.\ref{sec:app:sparse}), with modest empirical performance trade-offs. Details are in App.\ref{sec:app:complexity}.
\end{remark}

\textbf{Summary of the Properties} In redesigning the relationship between parameters and functional transformations, RBNs exhibit highly desirable properties: \textbf{1)} \textit{Parameter-Free Depth Scaling/Adaptation (analyzed in Sec.\ref{sec:ablation}):} Because the RBN cell is shared across recursive steps, increasing the functional depth $L$ does not instantiate additional transformation parameters. Therefore, functional depth becomes a controllable variable that can be scaled via adjusting $L$ and adapted via halting \citep{dehghaniuniversal}. \textbf{2)} \textit{Transformation-Level Heterogeneity (analyzed in App.\ref{sec:app:Inter2}):} RBN dynamically composes a shared basis dictionary to synthesize heterogeneous functional transformations across steps. Unlike weight sharing (e.g., Universal Transformer), which reuses the same transformation parameters across steps, this enables functional diversity without layer-specific parameters. \textbf{3)} \textit{Inherent Interpretability (analyzed in App.\ref{sec:app:Inter1}):} By grounding each recursive transformation in basis sets (e.g., B-splines), RBNs inherit the transparent, decomposable nature of basis-based models like KANs. The mappings synthesized at depth $l$ is able to be extracted and analyzed.

\section{Experiments}
We validate the parameter efficiency, expressivity, and elastic computation capabilities of RBNs via low-dimensional manifold approximation, high-dimensional visual representation learning, and comprehensive ablation studies. Additional evaluations on 16 mathematical functions and three PDEBench physical systems are provided in App.~\ref{sec:app:exp}, with detailed experimental settings in App.~\ref{sec:app:setup}.

\subsection{Toy Study: Functional Approximation on Manifolds}\label{sec:toystudy}
\begin{figure}
    \centering
    \includegraphics[width=\linewidth]{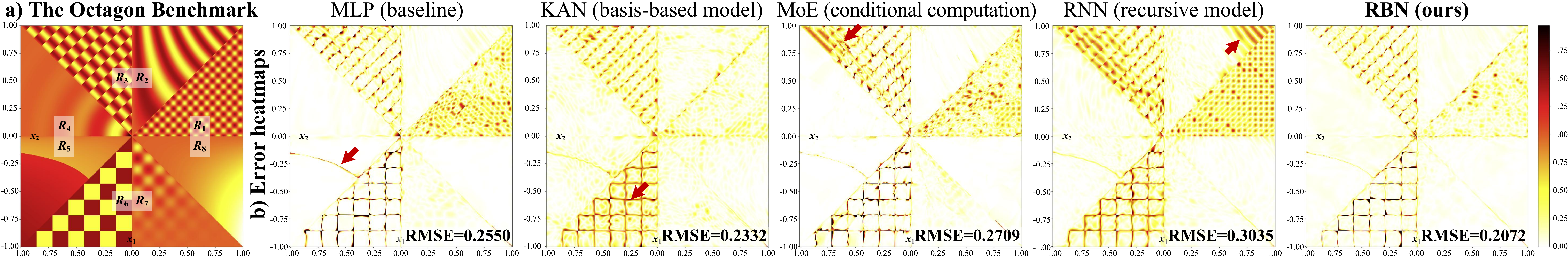}
    \caption{\textbf{Visualization of the Octagon Benchmark} Each heatmap (b) shows the error between the predicted function approximation and ground truth for MLP, KAN, MoE, RNN, and our RBN (optimal). RBN achieves the lowest overall RMSE while maintaining accuracy across all functional regions, showing the advantage of its dynamic function synthesis mechanism over fixed baselines.}
    \label{fig:octagon}
\end{figure}
\textbf{The Octagon Benchmark} To rigorously validate the expressivity and local adaptability of RBNs, we construct a spatially heterogeneous function approximation benchmark termed the \textbf{``Octagon''}, akin to a fighting cage (Fig.\ref{fig:octagon}a). The name reflects the topological structure of our arena: the input domain $(x_1, x_2)\in[-1, 1]^2$ is partitioned via polar coordinates $(r, \theta)$  into eight disjoint angular regions $\mathcal{R}_1$ to $\mathcal{R}_8$, each hosting a qualitatively distinct function (formulated in App.\ref{sec:app:octagon}). The regions collectively cover a broad spectrum of approximation-theoretic challenges: high-frequency oscillations, non-separable multiplicative interactions, sign discontinuities, radially decaying envelopes, and pure polynomial cross-terms. In particular, $\mathcal{R}_1$, $\mathcal{R}_2$, $\mathcal{R}_4$, $\mathcal{R}_7$, and $\mathcal{R}_8$ contain locally smooth functions, while $\mathcal{R}_3$, $\mathcal{R}_5$, and $\mathcal{R}_6$ contain discontinuities. Their combination evaluates the approximation of both smooth and discontinuous functions within a unified benchmark.

\textbf{Implementation} We evaluate RBN against MLP, KAN \citep{liukan}, MoE \citep{fedus2022switch}, and RNN \citep{sherstinsky2020fundamentals}. Models are trained on $10,000$ samples, validated on $2,000$ samples, and tested on a dense $300 \times 300$ grid to predict $F(x_1, x_2)$. To analyze capacity trade-offs, we sweep across depths $L \in \{2, 4, 12\}$ and varying widths, yielding parameter from $\sim 300$ to $185$M and $806$M. RBN uses a basis size $T=12$ and dictionary $K=8$. Performance is reported as global and per-region RMSE following KAN \citep{liukan}. All models are trained for $1,800$ epochs (App.\ref{sec:app:toystudy_details}).

\begin{figure}
    \centering
    \includegraphics[width=\linewidth]{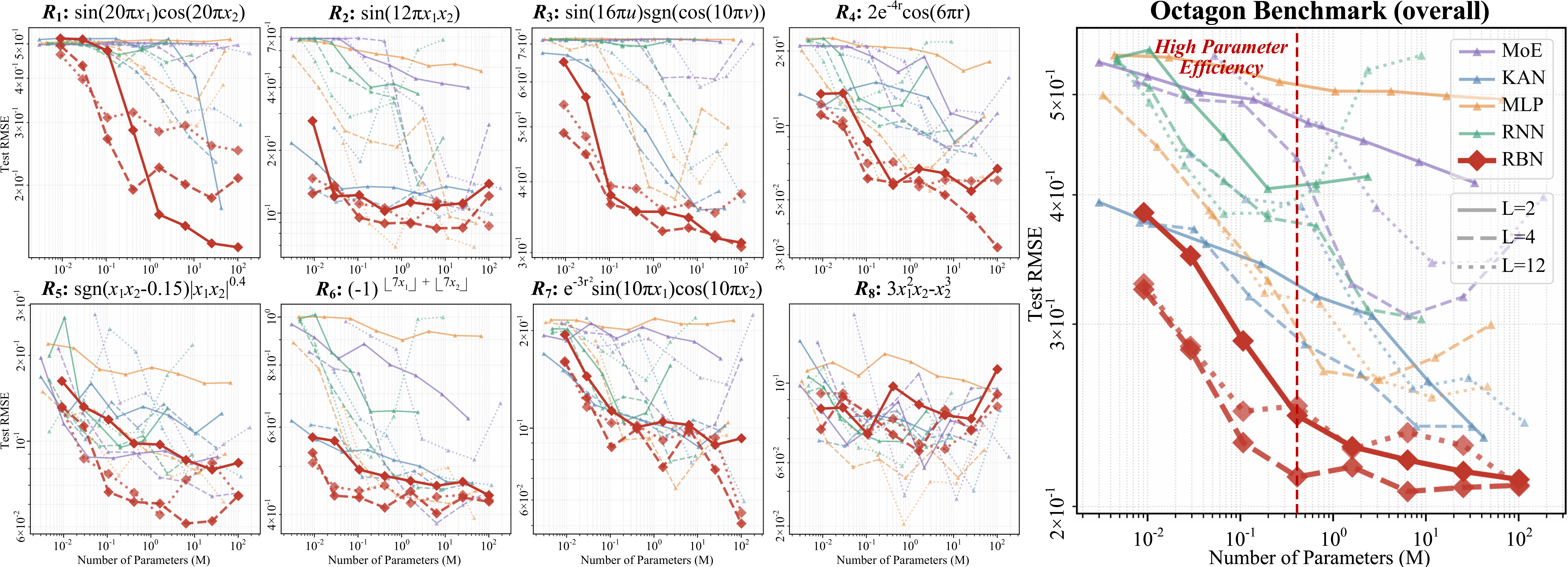}
    \caption{\textbf{Scaling Behaviors} across all eight regions ($\mathcal{R}_1$-$\mathcal{R}_8$) and the overall benchmark as a function of the number of parameters. The eight regional panels report RMSE separately for R1 through R8. The overall panel reports RMSE across the full test grid. Colors identify architectures. Solid, dashed, and dotted lines denote $L=2$, $L=4$, and $L=12$. Each marker represents a width setting at the indicated depth. Lower RMSE is better.}
    \label{fig:scale}
\end{figure}
Fig.\ref{fig:octagon} and Fig.\ref{fig:scale} jointly reveal the expressivity and scalability characteristics of each architecture on the Octagon Benchmark. We structure our analysis around three observations.

\textbf{Qualitative Analysis: Overcoming Topological Imbalances} As shown by the regional error distributions (Fig.\ref{fig:octagon}b), static baselines exhibit severe topological imbalances, performing well on specific functional regions at the expense of others. Deep MLPs mitigate checkerboard discontinuities ($\mathcal{R}_6$) but struggle with extreme high-frequency oscillations in $\mathcal{R}_1$, while KANs perform well on polynomial interactions ($\mathcal{R}_8$) but degrade substantially under compounded complexity and rotated discontinuities in $\mathcal{R}_3$. In contrast, RBN achieves a substantially more balanced error distribution and the lowest overall RMSE ($0.2072$), without catastrophic failure on individual regions. It performs particularly well on challenging regions such as $\mathcal{R}_1$ and $\mathcal{R}_4$ while remaining competitive across the others. By dynamically recomposing basis functions, RBN adapts to heterogeneous functional topologies while alleviating the cross-region interference or capacity bottlenecks of static baselines.

\textbf{Quantitative Analysis: High Parameter Efficiency} The scaling behaviors across varying parameter budgets reveal RBN's profound advantage in parameter efficiency. While baselines require exponential parameter growth to incrementally reduce overall error, our RBN achieves the best accuracy at a fraction of the parameter cost. Crucially, a lightweight RBN achieves an overall RMSE of $0.2141$ utilizing merely $0.42$M parameters. To merely approach this performance, the KAN architecture requires a large configuration, consuming over $42$M parameters to yield an inferior RMSE of $0.2332$. This empirical scaling is consistent with the approximation property in Theorem \ref{theo:bound} and the large discrete compositional space in Remark~\ref{remark:comb}, demonstrating RBN's strong expressivity while decoupling functional depth from parameter depth.

\textbf{Depth Robustness: Stabilizing Deep Recursive Synthesis} Beyond parameter efficiency, the dataset reveals a critical divergence in depth scaling stability. For conditional computation and recursive models, increasing functional depth triggers severe optimization collapse. For instance, increasing depth from $L=4$ to $L=12$ causes MoE's overall error to explode from $0.2709$ to $0.3982$, and RNN's error to degrade catastrophically from $0.3035$ to $0.5456$. KANs also exhibit visible saturation and slight degradation at $L=12$. Conversely, RBN maintains highly stable expressivity. While peak optimization is achieved at $L=4$ (RMSE $0.2072$), unrolling the RBN to deeper steps ($L=12$) avoids the catastrophic divergence of recurrent algorithms, maintaining a highly robust error trajectory ($\sim 0.2279$). Because the Learnable Basis Dictionary and Dynamic Composer are shared, unrolling the RBN to deeper steps synthesizes complex transformations without catastrophically inflating the optimization landscape, enabling robust functional synthesis.

\subsection{Application Experiment: Self-Supervised Learning in Vision}\label{sec:application}
\textbf{Visual RBN (ViR) and Implementation.} To evaluate RBN's scalability to high-dimensional vision, we instantiate ViR within the Masked Autoencoder (MAE) framework \citep{he2022masked}, asking whether a single foundation model can serve as an elastic computational primitive instead of training discrete variants at different capacities. ViR replaces ViT's layer stack with a single shared ViR Cell, combining Multi-Head Self-Attention \citep{dosovitskiyimage} with an RBN Cell, and is trained from scratch on ImageNet-100 \citep{tian2020contrastive}. During pre-training, we adopt stochastic depth sampling, $L_{\mathrm{train}}\sim\mathcal{U}(L_{\mathrm{min}},L_{\mathrm{max}})$, to learn depth-agnostic compositional rules and enable elastic inference at $L\in\{1,2,4,8\}$. ViR uses Top-1 activation, following MoEs \citep{fedus2022switch}, to reduce computation. We evaluate downstream transferability by linear probing on IN-100, SUN-397 \citep{xiao2010sun}, CIFAR-100 \citep{krizhevsky2009learning}, and Food-101 \citep{bossard2014food}, using ViT variants as FLOPs reference points. All ViR inference depths share the same pre-trained parameter reservoir. More details are provided in App.\ref{sec:app:setup}.

\textbf{Results and Analysis.} Tab.\ref{tab:arch} validates ViR's capacity for elastic visual representation, yielding two observations: \textbf{1)} \textit{Elastic Computation via Dynamic Unrolling:} Unlike ViTs with rigid layers, our ViR scales its representation at downstream tasks. Truncating a ViT-base to lower FLOPs budgets (1 or 2 blocks)substantially degrades its downstream representation quality (17.44\% and 28.85\% average accuracy). As the unrolling depth $L$ of ViR increases from 1 to 8, the accuracy improves robustly. Even at $L=1, 2$, ViR retains complete functional features (35.17\% and 44.64\%), showing effective functional synthesis without depth stacking. \textbf{2)} \textit{Favorable Compute-to-Accuracy Trade-off:} Using ViTs as FLOPs references, ViR shows a superior compute-accuracy curve. At $L=4$ (7.93G FLOPs), ViR operates at less than half the FLOPs of ViT-base (16.87G) while achieving a competitive 49.82\% average accuracy. When unrolled to $L=8$ (15.74G FLOPs), ViR reaches 54.82\%, outperforming the FLOPs-comparable ViT-base (51.48\%), with notable margins (e.g., 48.19\% vs. 42.25\% on CIFAR-100). These results demonstrate a favorable representation-to-FLOP trade-off for dynamic basis composition relative to the ViT references.
\begin{table}
  \centering
  \small
  \resizebox{\linewidth}{!}
  {
  \begin{tabular}{lccccccccccccccccccccccccc}
\Xhline{1pt}
    \multirow{2}{*}{\textbf{Networks}}
    & \multirow{2}{*}{\textbf{FLOPs (G)}}
    & \multicolumn{2}{c}{IN-100}
    & \multicolumn{2}{c}{SUN-397}
    & \multicolumn{2}{c}{CIFAR-100}
    & \multicolumn{2}{c}{Food-101}
    & \textbf{AVG}
    \\
    &
    & $\mathrm{Acc}_{1}$
    & $\mathrm{Acc}_{5}$
    & $\mathrm{Acc}_{1}$
    & $\mathrm{Acc}_{5}$
    & $\mathrm{Acc}_{1}$
    & $\mathrm{Acc}_{5}$
    & $\mathrm{Acc}_{1}$
    & $\mathrm{Acc}_{5}$
    & \%
    \\
    \hline
    ViT-tiny
    & 1.08
    & 20.16
    & 46.20
    & 8.31
    & 22.93
    & 22.72
    & 49.10
    & 16.72
    & 38.82
    & 28.12
    \\
    \cdashline{1-12}[0.8pt/2pt]
    ViT-base (\texttt{blk}$\times$1)
    & 1.51
    & 10.76
    & 30.32
    & 3.02
    & 10.25
    & 15.52
    & 38.20
    & 8.16
    & 23.29
    & 17.44
    \\
    ViT-base (\texttt{blk}$\times$2)
    & 2.91
    & 21.54
    & 48.26
    & 9.36
    & 24.46
    & 23.13
    & 50.26
    & 15.97
    & 37.84
    & 28.85
    \\
    ViT-base (\texttt{blk} all)
    & 16.87
    & 45.14
    & 75.18
    & 23.77
    & 47.60
    & 42.25
    & 72.97
    & 38.72
    & 66.19
    & 51.48
    \\
    \cdashline{1-12}[0.8pt/2pt]
    \color{lightgray}ViT-large
    & \color{lightgray}59.70
    & \color{lightgray}58.10
    & \color{lightgray}83.76
    & \color{lightgray}30.85
    & \color{lightgray}56.64
    & \color{lightgray}50.05
    & \color{lightgray}79.12
    & \color{lightgray}47.28
    & \color{lightgray}73.77
    & \color{lightgray}59.95
    \\
    \hline
    \textbf{Our ViR} ($L=1$)
    & 2.07
    & 26.88
    & 53.84
    & 13.54
    & 31.67
    & 32.63
    & 61.25
    & 19.45
    & 42.11
    & \textbf{35.17}
    \\
    \textbf{Our ViR} ($L=2$)
    & 4.02
    & 34.48
    & 63.22
    & 21.31
    & 44.06
    & 42.43
    & 70.66
    & 27.52
    & 53.43
    & \textbf{44.64}
    \\
    \textbf{Our ViR} ($L=4$)
    & 7.93
    & 41.80
    & 70.82
    & 25.22
    & 49.77
    & 45.91
    & 74.43
    & 32.04
    & 58.58
    & 49.82
    \\
    \textbf{Our ViR} ($L=8$)
    & 15.74
    & 47.54
    & 76.10
    & 29.80
    & 56.19
    & 48.19
    & 76.13
    & 38.74
    & 65.87
    & \textbf{54.82}
    \\
\Xhline{1pt}
  \end{tabular}
  }
  \caption{\textbf{Linear Probing Evaluation.} Top-1 and Top-5 accuracy across four datasets for models pre-trained on IN-100 via MAE. The same pre-trained ViR is elastically evaluated at different inference depths ($L\in\{1,2,4,8\}$), demonstrating representation scaling across varying FLOP budgets. ViT variants are reported as FLOP reference points.\texttt{blk} means blocks.}\label{tab:arch}
\end{table}

\begin{figure}[h]
    \centering
    \includegraphics[width=\linewidth]{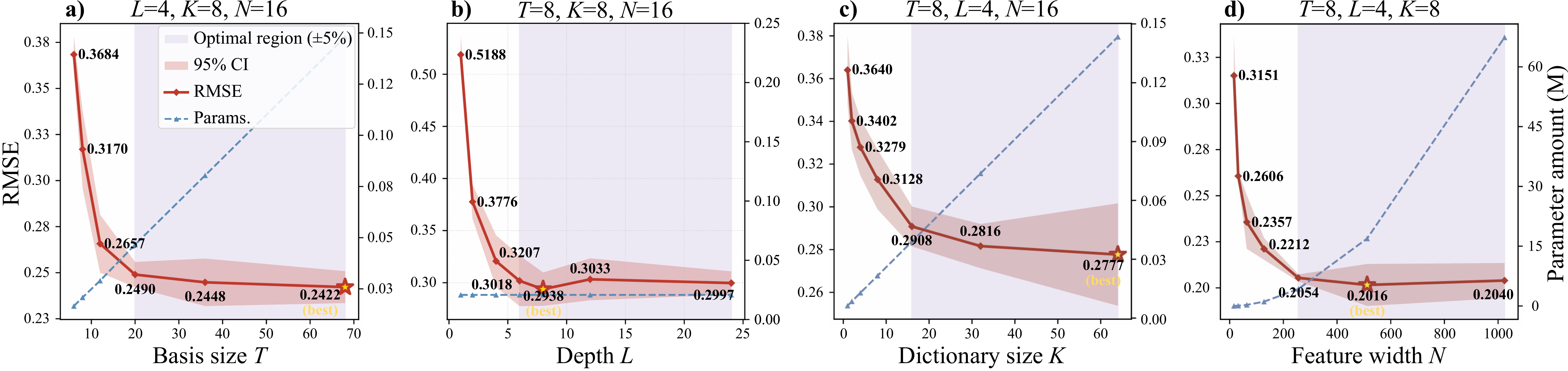}
    \caption{\textbf{Ablation of Hyper-parameters.} The panels show the impact of scaling \textbf{a)} basis size $T$, \textbf{b)} recursive depth $L$, \textbf{c)} dictionary size $K$, and \textbf{d)} feature width $N$ on the Octagon Benchmark. Red line is the mean RMSE (left axis) over five runs with a 95\% confidence interval (CI), blue line is the parameter count (right axis), and the purple shaded region is the optimal region (5\% best RMSE).}
    \label{fig:ablation}
\end{figure}
\subsection{Ablation Study and Analysis}\label{sec:ablation}
To validate the foundational claims of \textit{dynamic functional synthesis}, we dissect the scaling behaviors of RBN's compositional space and depth. More ablations and analysis are in App.\ref{sec:app:exp}.

\textbf{Hyper-Parameter Ablation} To validate the complexity-capacity trade-offs of RBN, we analyze its hyper-parameters on the Octagon Benchmark over 5 runs (Fig.\ref{fig:ablation}). \textbf{a)} Increasing the basis size $T$ reduces approximation error, consistent with the truncation term $C_1\mathcal{E}_{\mathrm{basis}}(T)$, with RMSE dropping from 0.3684 at $T=6$ to 0.2490 at $T=20$ before reaching diminishing returns around $T\in[20,68]$. \textbf{b)} Increasing the unrolling depth $L$ reduces RMSE from 0.5188 at $L=1$ to 0.2938 at $L=8$ while keeping the parameter budget unchanged, demonstrating stable recursive optimization. \textbf{c)} Increasing the dictionary size $K$ improves coefficient-space coverage and reduces approximation error from 0.3640 at $K=1$ to 0.2777 at $K=64$, although $K>16$ yields diminishing returns with higher parameter cost and variance. \textbf{d)} Increasing the feature width $N$ improves functional capacity but quadratically inflates the parameter budget. These trends show that RBN balances basis span, dictionary capacity, and depth to effectively exploit its compositional space.

\begin{figure}[!t]
    \centering
    \includegraphics[width=1\linewidth]{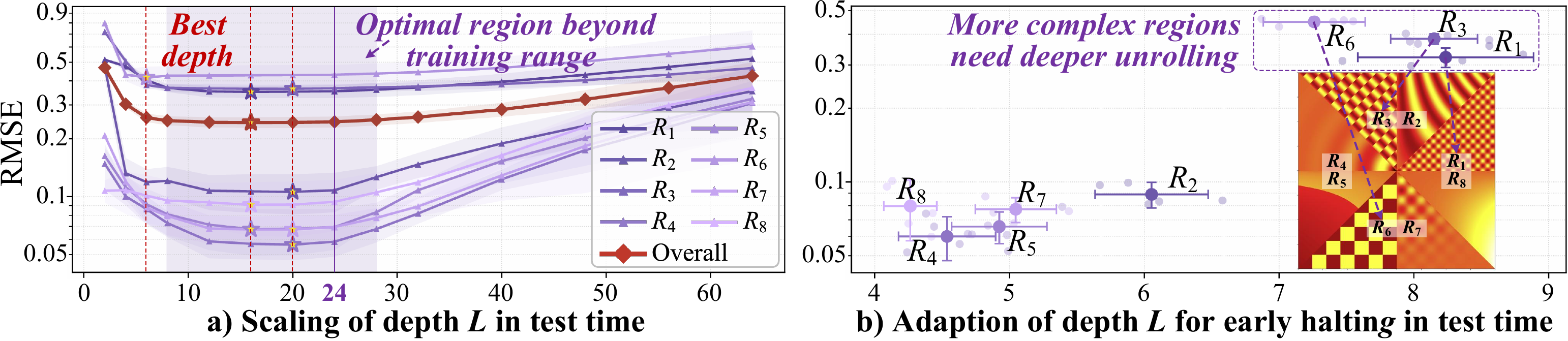}
    \caption{\textbf{Analysis of Test-time Depth Scaling and Adaptation.} \textbf{a)} RBN generalizes beyond its training-depth range under test-time unrolling, while excessive depth eventually degrades performance. \textbf{b)} An ACT-style halting mechanism \citep{dehghaniuniversal,graves2016adaptive} enables RBN to automatically allocate different inference depths across functional regions, with more challenging regions receiving deeper computation. Results report the mean and 95\% CI over five runs.}
    \label{fig:depth_scaling}
\end{figure}

\textbf{Analysis of Test-time Depth Scaling.}
An advantage of decoupling functional depth from the parameter budget is that the same trained RBN can be elastically unrolled to different depths at test time without additional parameters. We train RBN with stochastic depth sampling, $L_{\mathrm{train}}\sim\mathcal{U}(2,24)$, exposing the shared RBN cell to varying recursive depths during training, and vary the unrolling depth at inference (Fig.\ref{fig:depth_scaling}a). We evaluate depths beyond the training range to test the expandability of the learned composition. RBN maintains stable performance under depth extrapolation, showing that its functional depth is not restricted to the depths observed in training. However, the benefit of additional computation eventually saturates, and excessively deep unrolling leads to gradual performance degradation. Thus, parameter-free depth scaling makes test-time depth a flexible inference variable, but does not imply that increasing depth monotonically improves performance. The region-wise trajectories further suggest that smooth functional structures tend to stabilize at shallower depths, whereas more spatially varying structures benefit from additional recursive refinement. This is consistent with the progressive functional morphing observed in App.~\ref{sec:app:Inter2}. This observation motivates adapting the depth to the computational requirements of individual inputs.

\textbf{Analysis of Test-time Depth Adaptation.}
The depth-scaling results reveal that different functional regions favor different amounts of recursive computation, motivating adaptive inference depth. Therefore, we augment RBN with an ACT-style halting mechanism \citep{graves2016adaptive,dehghaniuniversal} (App.\ref{sec:app:halting}), which determines at each recursive step whether computation should continue, subject to a maximum depth of $L_{\max}=24$. The halting mechanism is jointly optimized with RBN using the standard ACT ponder loss, encouraging a balance between prediction quality and computational depth. Importantly, it does not alter the shared RBN cell or introduce step-specific transformation parameters, but only determines how many recursive steps are executed for each input. As shown in Fig.\ref{fig:depth_scaling}b, the learned halting depths vary systematically across the Octagon regions: challenging regions such as $\mathcal{R}_1$, $\mathcal{R}_3$, and $\mathcal{R}_6$ receive deeper computation, whereas simpler regions terminate substantially earlier. These results show that RBN can convert functional depth from a manually specified inference variable into an input-adaptive execution variable.

\section{Conclusion}
This paper proposes \textbf{Recursive Basis Networks (RBNs)}, which decouple functional depth from parameter depth by replacing layer-wise parameter stacking with recursive functional synthesis over a finite shared basis dictionary. Through input-conditioned composition, RBNs dynamically synthesize heterogeneous functional transformations across recursive steps, allowing functional depth to expand without instantiating additional transformation parameters. Across heterogeneous function approximation and high-dimensional visual representation learning, RBNs demonstrate strong parameter efficiency, competitive representation quality, and flexible inference-time depth scaling. More fundamentally, RBNs shift neural scaling from accumulating depth-specific parameters toward repeatedly recomposing a finite parameter reservoir, providing a new architectural route to derive growing functional complexity from finite primitives, an instantiation of the principle of ``infinite from finite'' \citep{humboldt1988language}. This flexibility trades parameter growth for recursive computation: deeper unrolling incurs additional computational cost and does not necessarily yield monotonic performance gains, motivating more efficient adaptive halting and sparse functional composition.

\section*{Acknowledgements}
This work was supported in part by the National Institutes of Health (NIH) under Grants R01HL173186, R01HL177813, and by the National Science Foundation (NSF) under Grant No. 2306545. We thank the Jetstream2 from the ACCESS program for the computational support.

\paragraph{AI use statement} In this work, we used generative AI tools to optimize the writing and have checked the content manually. We take responsibility for the final content of this work, including text, claims, or artifacts produced with the aid of generative AI.

\bibliography{iclr2027_conference}
\bibliographystyle{iclr2027_conference}

\newpage
\appendix

\section*{Organization of the Appendix}
To provide a comprehensive supplement to the main text, this appendix is organized to guide the reader through theoretical foundations, reproducibility details, and extended empirical analyses:

\begin{itemize}[leftmargin=*, label=$\diamond$, itemsep=6pt]
    \item \textbf{Appendix \ref{sec:app:related_works}: Extended Discussion of Related Works} \\
    Provides a deeper contextualization of the proposed RBNs against existing architectural paradigms.
    
    \item \textbf{Appendix \ref{sec:app:theoryandcomple}: Theoretical Proofs and Complexity Analysis} \\
    Contains the formal proof for Theorem~\ref{theo:bound} and a detailed discussion of the computational complexity and capacity trade-offs.

    \item \textbf{Appendix \ref{sec:app:elastic}: Complementary Strategies for Elastic Computation} \\
    Details the training- and inference-time strategies that complement RBN, including stochastic depth sampling, sparse functional composition, and adaptive halting.
    
    \item \textbf{Appendix \ref{sec:app:setup}: Detailed Architecture and Experimental Setups} \\
    Outlines the complete configurations, including the Octagon Benchmark formulations, hyper-parameters, and ViR architectures, improving reproducibility.
    
    \item \textbf{Appendix \ref{sec:app:exp}: Additional Experiments and Ablations} \\
    Presents extensive empirical evaluations, including functional approximation tasks, PDEBench results, structural ablation studies and analysis.
    
    \item \textbf{Appendix \ref{sec:app:interpretability}: Interpretability of RBNs} \\
    Offers a deep dive into the ``white-box'' nature of RBNs, visualizing the dynamic functional synthesis and progressive depth morphing.
    
    \item \textbf{Appendix \ref{sec:app:futuredirection}: Limitations and Future Directions} \\
    Discusses current limitations and directions for complementary technologies and potential architectural variants.
\end{itemize}

\section{Extended Discussion of Related Works} 
\label{sec:app:related_works}
\begin{figure}[!b]
    \centering
    \includegraphics[width=\linewidth]{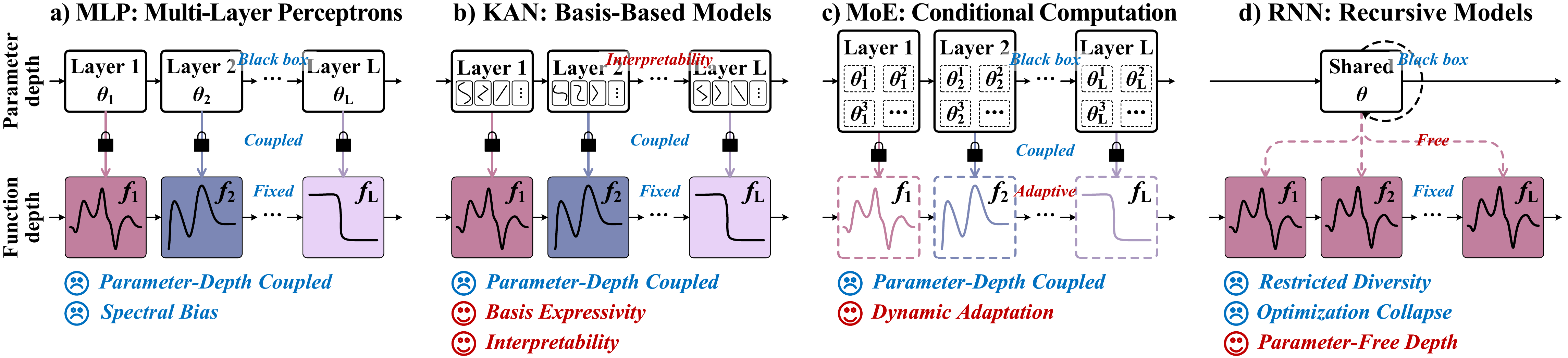}
    \caption{\textbf{Comparison of Architectural Paradigms.} The diagrams illustrate how different models map their parameter budget (top row) to functional transformation steps (bottom row). The padlock icon denotes an architectural coupling where scaling functional depth necessitates instantiating additional parameter layers. \textbf{a) MLPs} enforce a rigid mapping with static weights and suffer from spectral bias. \textbf{b) KANs} construct learnable basis functions that achieve high expressivity and interpretability, yet their capacity remains structurally bottlenecked by layer-wise parameter instantiation. \textbf{c) MoEs} unlock dynamic functional adaptation (indicated by dashed boxes) but still require massive layer-specific parameter inflation and risk routing collapse. \textbf{d) RNNs} decouple parameter depth from functional depth via weight sharing (``Free''), but apply structurally homogeneous transformations across steps, which restricts representation diversity and triggers optimization collapse.}
    \label{fig:app:related}
    \vspace{0.5cm}
\end{figure}

We discuss the paradigms surrounding our proposed RBNs. We position RBNs against the foundational baseline of dense networks and at the intersection of three key architectural paradigms (Fig.\ref{fig:app:related} and Fig.\ref{fig:app:related_RBN}): basis-based models \citep{liukan,park1991universal}, conditional-computation models \citep{ha2017hypernetworks,dai2024deepseekmoe,fedus2022switch}, and recursive models \citep{sherstinsky2020fundamentals,dehghaniuniversal}. RBN is the first paradigm to simultaneously achieve basis expressivity, input-conditioned adaptability, and parameter-free depth scaling within a unified framework.

\textbf{Multi-Layer Perceptrons and Static Parameterization} MLPs form the backbone of modern representation learning, acting as the ubiquitous feed-forward mechanism in architectures like Transformers \citep{vaswani2017attention}. While their universal approximation capabilities are well-established \citep{cybenko1989approximation}, MLPs rely on a rigid architectural scaling law: expanding functional capacity dictates the sequential instantiation of independent, static parameter layers. This coupling inherently binds the model's functional depth to its total parameter budget. Furthermore, dense MLPs are susceptible to spectral bias \citep{rahaman2019spectral}, requiring massive parameter over-provisioning to capture variations or complex topological shifts which are non-linear distribution. Our RBN departs from this one-to-one coupled parameterization paradigm. It abandons the static stacking of discrete layers in favor of dynamic functional synthesis. By extracting representations from a basis dictionary, RBN enables basis expressivity with powerful non-linear fitting ability, while rendering the functional depth independent of its parameter budget.

\begin{figure}
    \centering
    \includegraphics[width=0.7\linewidth]{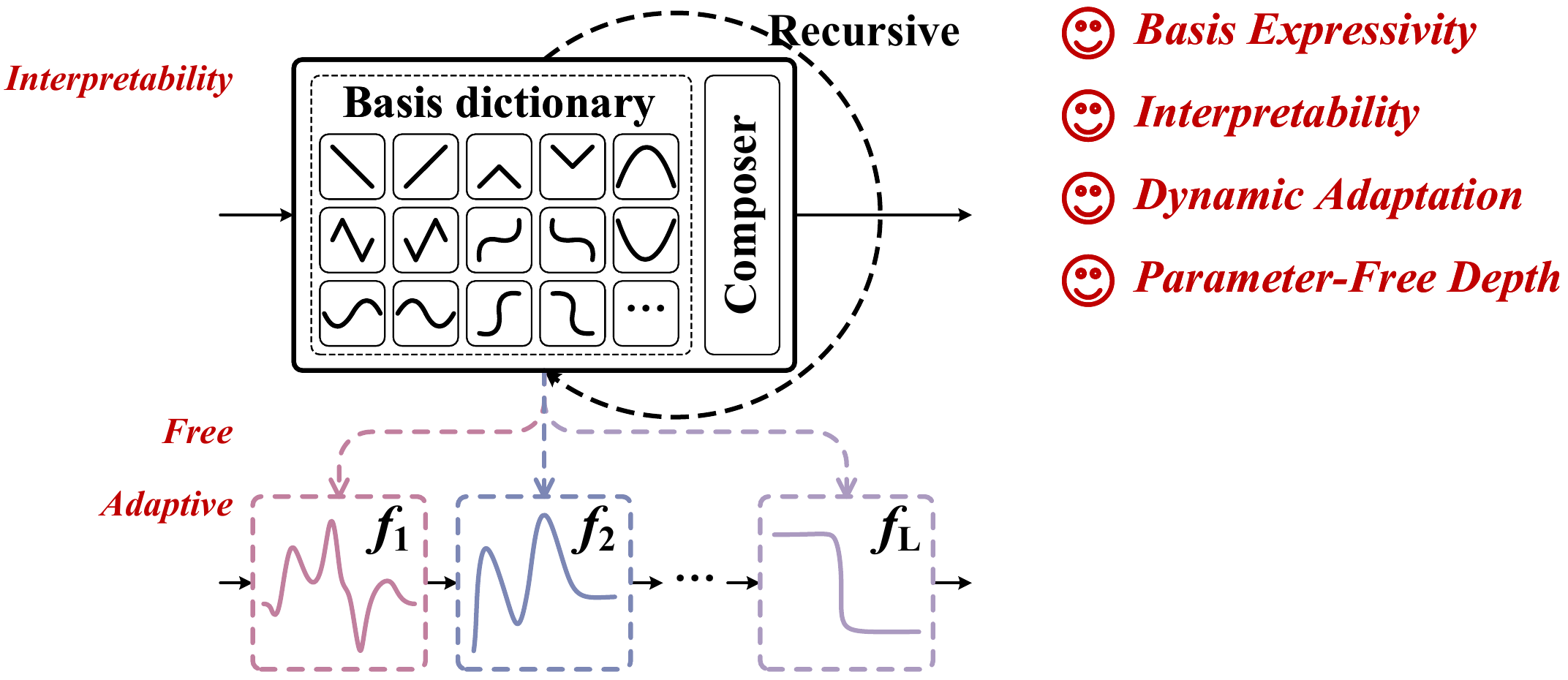}
    \caption{(Continued from the Fig.\ref{fig:app:related}) \textbf{RBN Architectural Paradigm.} Our RBN is structurally designed to unify the disjoint advantages shown in Fig.\ref{fig:app:related}, including basis expressivity, dynamic adaptation, and parameter-free depth, while eliminating their intrinsic bottlenecks (blue indicators).}
    \label{fig:app:related_RBN}
\end{figure}

\textbf{Basis-Based Models for Functional Approximation} The foundation of expressing complex multivariate functions via univariate bases stems from the Kolmogorov-Arnold representation theorem \citep{kolmogorov1963representation}. Historically, Radial Basis Function (RBF) networks \citep{park1991universal} and spline-based models \citep{schumaker2007spline} capitalized on this to achieve functional approximation. Recently, KANs \citep{liukan} revitalized this paradigm by replacing fixed linear weights with learnable B-splines, demonstrating superior parameter efficiency and interpretability over MLPs. However, conventional KANs stack basis-function layers with independently parameterized coefficients, so increasing depth generally requires additional layer-specific parameters. ProjKAN~\citep{arslan2026projkan} explores parameter efficiency through projection-based layer merging and width pruning in KANs. Recent adaptive KAN variants, such as InfinityKAN and RGA-KAN \citep{alesiani2025variational,rigas2026training}, explore learnable basis capacity and improved depth stability, whereas RBN focuses on synthesizing step-specific transformations through dynamic composition over a shared basis dictionary. Instead of assigning static bases to each layer, our RBN maintains a global Learnable Basis Dictionary. By dynamically composing these shared bases, RBN retains the non-linear expressivity of KANs while decoupling capacity from layer count.

\textbf{Conditional-Computation Models for Dynamic Adaptation} Adjusting network parameters or pathways in response to input context has been explored through dynamic routing and meta-learning~\citep{bengio2013estimating}. Historically, early conditional execution algorithms like HyperNetworks \citep{ha2017hypernetworks} capitalized on this to achieve input-dependent functional adaptation. Recently, MoEs \citep{dai2024deepseekmoe,fedus2022switch,chen2022towards,cai2025survey} revitalized this by routing inputs to a sparse subset of specialized modules, demonstrating superior capacity scaling over dense networks. However, MoEs route representations to discrete and statically instantiated experts, requiring a dedicated parameter set per layer to scale functional capacity. Unlike MoEs  \citep{fedus2022switch} that route inputs to predefined experts or HyperNetworks \citep{ha2017hypernetworks} that directly generate transformation parameters, RBN dynamically synthesizes functional transformations through coefficient-level composition over a shared basis dictionary, retaining the adaptability of conditional models while eliminating the need for layer-wise parameter inflation.

\textbf{Recursive Models for Weight-Shared Scaling} The desire to decouple functional depth from parameter depth has long
motivated weight-sharing architectures. RNNs \citep{sherstinsky2020fundamentals} unroll a shared transformation over temporal or depth sequences. Recent recursive architectures, including ItrSA++ and LoopFormer \citep{kubo2026cvoting,jeddi2026loopformer}, explored attention-based iterative computation and elastic-depth execution through shared recursive parameterization. Universal Transformers \citep{dehghaniuniversal} and Deep Equilibrium Models (DEQs) \citep{bai2019deep} further tied weights across layers to support iterative computation. However, these approaches reuse the same transformation parameters across recursive steps, which can constrain step-specific functional specialization and introduce optimization difficulties in deep recursive computation, including vanishing or exploding gradients \citep{pascanu2013difficulty}. In contrast, RBN retains a shared parameter reservoir while explicitly synthesizing step-specific functional coefficients through input-conditioned composition over the shared basis dictionary. This enables heterogeneous functional transformations across recursive steps without introducing layer-specific parameters.

\section{Theoretical Proofs and Complexity Analysis}\label{sec:app:theoryandcomple}
\subsection{Proof of Theorem~\ref{theo:bound}}
\label{sec:app:proof}
This section provides the formal proof for Theorem \ref{theo:bound}. The core objective is to demonstrate that an RBN with a shared basis dictionary can approximate deep functional compositions while fully decoupling the parameter budget from the functional depth $L$. We decompose the total approximation error into two components using the triangle inequality. Let $F^*$ denote the ideal compositional function where the intermediate coefficients $c^*_{l,t}$ are optimally specified by the basis expansion (unconstrained by the dictionary). The total error is bounded by:
\begin{equation}
\begin{matrix}
    \|F - F^{T,K}_{\mathrm{RBN}}\|_\infty \leq \underbrace{\|F - F^*\|_\infty}_{\text{Basis Truncation Error}} + \underbrace{\|F^* - F^{T,K}_{\mathrm{RBN}}\|_\infty}_{\text{Dictionary Composition Error}}.
\end{matrix}\label{equ:app:full_error}
\end{equation}

\textbf{Bounding the Basis Truncation Error} 
The first term, $\|F-F^*\|_\infty$, measures the capacity of the chosen basis set to span the target function space assuming optimal coefficients. Classical approximation theory establishes that finite basis expansions progressively reduce approximation error as the basis resolution increases, with the convergence rate determined by the regularity of the target function and the approximation properties of the basis family \citep{pinkus1999approximation,schumaker2007spline}. Accordingly,  for the basis approximation considered in Theorem~\ref{theo:bound}, we define the maximum basis approximation error $\mathcal{E}_{\mathrm{basis}}(T)$ as:
\begin{equation}
\begin{matrix}
    \mathcal{E}_{\mathrm{basis}}(T)=\sup_{l}\inf_{\mathbf{c}_l\in\mathbb{R}^{T}}\|f_l-\sum_{t=1}^{T}c_{l,t}\phi_t\|_\infty.
\end{matrix}
\end{equation}
This term measures the worst-case approximation error of the finite basis expansion across the required functional transformations. Since RBN employs degree-$p$ B-spline basis functions, classical spline approximation theory \citep{schumaker2007spline} provides an explicit convergence rate. For quasi-uniform knots with maximum spacing $\mathcal{O}(T^{-1})$ and target transformations $f_l$ with bounded $r$-th derivatives ($1\leq r\leq p+1$), the optimal coefficients $c_{l,t}^*$ satisfy
\begin{equation}
\begin{matrix}
\left\|f_l-\sum_{t=1}^{T}c_{l,t}^*\phi_t\right\|_\infty
\leq CT^{-r}\|f_l^{(r)}\|_\infty,
\end{matrix}
\end{equation}
where $C$ depends on the spline degree, smoothness order, knot regularity, and fixed approximation domain, but is independent of $T$ and $l$. Taking the supremum over $l$ yields
\begin{equation}
\begin{matrix}
\mathcal{E}_{\mathrm{basis}}(T)\leq CT^{-r}\sup_{l}\|f_l^{(r)}\|_\infty.
\end{matrix}\label{equ:app:basis_error}
\end{equation}
Thus, under the stated smoothness assumptions, the basis truncation error converges at rate $\mathcal{O}(T^{-r})$. This establishes the basis approximation error at each recursive step.

\textbf{Bounding the Dictionary Composition Error} 
The second term, $\|F^* - F^{T,K}_{\mathrm{RBN}}\|_\infty$, bounds the error from our functional synthesis in the dictionary. Instead of allowing arbitrary coefficients $c^*_{l,t}$, RBN constrains the coefficients to be a combination of profiles drawn from a shared dictionary $\mathbf{W} \in \mathbb{R}^{K \times T}$. Specifically, for any step $l$ and basis $t$, the synthesized coefficient is $c_{l,t} = \mathbf{w}_t^\top \mathbf{s}^l_t$, where $\mathbf{s}^l_t \in \mathbb{R}^{K}$denotes the normalized compositional weights produced by the composer. Since the softmax normalization ensures $s_k \geq 0$ and $\sum_{k=1}^{K}s_k=1$, we define the maximum composition error $\mathcal{E}_{\mathrm{com}}(K)$ as:
\begin{equation}
\begin{matrix}
    \mathcal{E}_{\mathrm{com}}(K):=\mathcal{E}_{\mathrm{com}}^{\mathrm{actual}}(K)=\sup_{l,t}|c^*_{l,t}-\mathbf{w}_t^\top\mathbf{s}|_\infty.
\end{matrix}
\end{equation}
Here, the compositional states $\mathbf{s}_{l,t}$ are input-conditioned, and the $\ell_\infty$ norm takes the supremum over the corresponding input domain. This term measures the error between the coefficients $c_{l,t}^{*}$ of the B-spline approximation and the coefficients synthesized by the Dynamic Composer.

Since the composition weights are nonnegative and sum to one, $\mathbf{w}_t^\top\mathbf{s}$ is a convex combination of the dictionary candidates. The corresponding coefficient range is the interval $[\min_k w_{k,t},\max_k w_{k,t}]$. Therefore, the ideal dictionary composition error is characterized by
\begin{equation}
\begin{matrix}
\mathcal{E}_{\mathrm{com}}^{\mathrm{ideal}}(K)=\sup_{l,t}\operatorname{dist}\left(c_{l,t}^*,[\min_k w_{k,t},\max_k w_{k,t}]\right).
\end{matrix}
\end{equation}
For the actual Dynamic Composer, the predicted weights may not achieve the optimal dictionary composition. We define the routing approximation error as
\begin{equation}
\begin{matrix}
\epsilon_{\mathrm{route}}(K)=\sup_{l,t}\left|\mathbf{w}_t^\top\mathbf{s}^l_t-\operatorname{clip}(c_{l,t}^*,\min_k w_{k,t},\max_k w_{k,t})\right|_\infty,
\end{matrix}
\end{equation}
where $\operatorname{clip}(c,a,b)=\min\{\max\{c,a\},b\}$ denotes the closest value to $c$ within $[a,b]$. By the triangle inequality, the actual coefficient approximation error satisfies
\begin{equation}
\begin{matrix}
\mathcal{E}_{\mathrm{com}}^{\mathrm{ideal}}(K)
\leq
\mathcal{E}_{\mathrm{com}}^{\mathrm{actual}}(K)
\leq
\mathcal{E}_{\mathrm{com}}^{\mathrm{ideal}}(K)
+\epsilon_{\mathrm{route}}(K)
\end{matrix}
\end{equation}
Substituting the convex-hull characterization derived above yields
\begin{equation}
\begin{matrix}
\mathcal{E}_{\mathrm{com}}^{\mathrm{actual}}(K)
\leq
\sup_{l,t}
\operatorname{dist}
\left(
c_{l,t}^{*},
[\min_k w_{k,t},\max_k w_{k,t}]
\right)
+
\epsilon_{\mathrm{route}}(K)
\end{matrix}\label{equ:app:com_error}
\end{equation}
Thus, the actual coefficient error is bounded by dictionary coverage and routing approximation errors. Increasing $K$ may improve coefficient coverage, while the actual approximation accuracy also depends on the Dynamic Composer.

\textbf{Depth-dependent Error Propagation}
We analyze how local approximation errors propagate through recursive depth $L$ under Lipschitz continuity. Combining the bounds on basis truncation and dictionary composition errors (Eqs. \ref{equ:app:full_error}, \ref{equ:app:basis_error}, and \ref{equ:app:com_error}), the local approximation error satisfies
\begin{equation}
\begin{matrix}
\|f_l-f_l^{\mathrm{RBN}}\|_\infty\leq\mathcal{E}_{\mathrm{basis}}(T)+\mathcal{E}_{\mathrm{com}}^{\mathrm{ideal}}(K)+\epsilon_{\mathrm{route}}(K).
\end{matrix}
\end{equation}

For the complete depth-$L$ composition, assume the target and ideal basis-approximated residual transitions in Eq.\ref{equ:rbn} are $\kappa_l$-Lipschitz on a common state domain containing the relevant trajectories, with all shifted inputs lying in the approximation domain. Let $\delta_l$ denote the maximum local approximation error and $e_l$ the accumulated state error after step $l$. By Lipschitz continuity,
\begin{equation}
\begin{matrix}
e_l\leq\kappa_l e_{l-1}+\delta_l,\ e_0=0.
\end{matrix}
\end{equation}
Recursively applying this inequality gives
\begin{equation}
\begin{matrix}
e_L\leq\sum_{l=1}^{L}\delta_l\prod_{j=l+1}^{L}\kappa_j.
\end{matrix}\label{equ:supp:inequality}
\end{equation}
Denote the depth-dependent propagation factor by $S_L=\sum_{l=1}^{L}\prod_{j=l+1}^{L}\kappa_j$. This factor characterizes the worst-case propagation of local approximation errors. When $\kappa_l=\kappa>1$, $S_L$ can grow exponentially with depth. However, this worst-case bound does not imply that the actual approximation error necessarily increases exponentially. In RBN, recursive transformations are jointly optimized through the final task loss, and their learned approximation behavior is not determined by $S_L$ alone. Such depth-dependent error propagation follows from Lipschitz continuity of sequential transformations and is not specific to RBN.

Applying this propagation bound separately to basis truncation and dictionary composition yields
\begin{equation}
\begin{matrix}
\|F-F^*\|_\infty\leq\mathcal{E}_{\mathrm{basis}}(T)\sum_{l=1}^{L}\prod_{j=l+1}^{L}\kappa_j,
\end{matrix}
\end{equation}
and
\begin{equation}
\begin{matrix}
\|F^*-F_{\mathrm{RBN}}^{T,K}\|_\infty\leq\left[\mathcal{E}_{\mathrm{com}}^{\mathrm{ideal}}(K)+\epsilon_{\mathrm{route}}(K)\right]\sum_{l=1}^{L}\prod_{j=l+1}^{L}\kappa_j.
\end{matrix}
\end{equation}

Combining these results with the refined basis approximation bound yields
\begin{equation}
\begin{aligned}
& \|F-F_{\mathrm{RBN}}^{T,K}\|_\infty\leq \\ 
& [
CT^{-r}\sup_{1\leq l\leq L}\|f_l^{(r)}\|_\infty
+\sup_{l,t}\operatorname{dist}
(c_{l,t}^*,[\min_k w_{k,t},\max_k w_{k,t}])
+\epsilon_{\mathrm{route}}(K)
]\times
\sum_{l=1}^{L}\prod_{j=l+1}^{L}\kappa_j.
\end{aligned}
\end{equation}
The resulting bound accounts for both basis truncation and dictionary composition errors, which share the same propagation factor $S_L$. Therefore, the constants in Theorem~\ref{theo:bound} can be chosen as $C_1=C_2=S_L$, characterizing their depth dependence. Furthermore, following contraction-based stability analysis of recurrent networks~\citep{miller2018stable}, we consider the case where the complete residual transitions in Eq.~\ref{equ:rbn} satisfy the uniform contractivity condition $\kappa_l\leq\kappa<1$. If the local approximation errors satisfy $\delta_l\leq\bar{\delta}$ for all $l$, with $\bar{\delta}$ independent of depth, Eq.~\ref{equ:supp:inequality} yields $e_L\leq\bar{\delta}\frac{1-\kappa^L}{1-\kappa}\leq\frac{\bar{\delta}}{1-\kappa}.$ Consequently, $S_L\leq 1/(1-\kappa)$, establishing a depth-uniform approximation bound under contractive recursive dynamics. Furthermore, if $\delta_l\to0$, then $e_L\to0$.

\textbf{Relation to Compositional Space}

The approximation bound above is independent of the compositional space in Remark~\ref{remark:comb}. Under top-1 composition, the $T$ basis functions independently select from $K$ candidate coefficient profiles, yielding up to $K^T$ discrete joint routing configurations. Therefore, when $K^T \gg L$, the available routing configurations are substantially more numerous than the $L$ transformation steps required by the recursive composition. This compositional space provides diversity for step-specific functional synthesis, whereas $\mathcal{E}_{\mathrm{com}}(K)$ measures how accurately the Dynamic Composer synthesizes the coefficients required by the target transformations from the shared dictionary. In particular, the $K^T$ counting argument does not itself determine $\mathcal{E}_{\mathrm{com}}(K)$.

\textbf{Parameter Complexity Analysis} 
Finally, we evaluate the parameter budget required to achieve this bound. The total parameter count is determined by three shared components:
\begin{itemize}[leftmargin=*]
    \item \textit{Dynamic Composer:} The learnable projection matrix $\pi\in\mathbb{R}^{N\times KT}$.
    \item \textit{Learnable Basis Dictionary:} $\mathbf{W} \in \mathbb{R}^{K \times T}$.
    \item \textit{Basis Functions:} The parameters defining $\{\phi_t\}_{t=1}^T$.
\end{itemize}
The dominant term scales as $\mathcal{O}(N^2TK)$. None of these components are indexed by the depth variable $l$. Because the parameters are shared across the recursive depth unrolling (Eq.\ref{equ:rbn}), the parameter complexity remains bounded by $\mathcal{O}(N^2TK)$ regardless of how large $L$ becomes. This completes the proof that RBN achieves functional depth scaling decoupled from parameter expansion.

\subsection{Computational Complexity and Capacity Trade-off}
\label{sec:app:complexity}
In this section, we provide a formal analysis of the parameter and computational complexity of our RBN. While RBN drastically compresses the parameter budget, it incurs a higher computational cost (FLOPs) per functional transformation step compared to linear projections. This reflects a deliberate architectural trade-off: shifting the expressivity bottleneck from static memory footprint to dynamic computational cycles. Tab.\ref{tab:complexity} summarizes the asymptotic complexities for an input/output dimension $N$, depth $L$, basis size $T$, and dictionary size $K$ (for MoE, $E$ denotes the number of experts, and we assume that the expert is realized by MLP).
\begin{table}[h]
    \centering
    \small
    \resizebox{\linewidth}{!}
    {
    \begin{tabular}{lccc}
        \Xhline{1pt}
        \textbf{Architecture} 
        & \textbf{Parameter Budget} 
        & \textbf{Computational Cost (FLOPs)} 
        & \textbf{Compositional Space} 
        \\
        \hline
        \textbf{MLP} \citep{lecun2015deep} 
        & $\mathcal{O}(N^2\cdot L)$ 
        & $\mathcal{O}(N^2\cdot L)$ 
        & $\mathcal{O}(L)$ 
        \\
        \textbf{RNN} \citep{sherstinsky2020fundamentals} 
        & $\mathcal{O}(N^2)$ 
        & $\mathcal{O}(N^2\cdot L)$ 
        & $\mathcal{O}(1)$ 
        \\
        \textbf{MoE (Top-1)} \citep{fedus2022switch} 
        & $\mathcal{O}(N^2 \cdot E \cdot L)$ 
        & $\mathcal{O}(N^2\cdot L)$ 
        & $\mathcal{O}(E^L)$ 
        \\
        \textbf{KAN} \citep{liukan} 
        & $\mathcal{O}(N^2\cdot T \cdot L)$ 
        & $\mathcal{O}(N^2\cdot T \cdot L)$ 
        & $\mathcal{O}(L)$ 
        \\
        \hline
        \textbf{RBN (\textit{top-K})} 
        & $\mathcal{O}(N^2\cdot T \cdot K)$ 
        & $\mathcal{O}(N^2\cdot T \cdot K \cdot L)$ 
        & $\mathcal{O}(K^T)$ 
        \\
        \textbf{RBN (\textit{top-1}*)} 
        & $\mathcal{O}(N^2\cdot T \cdot K)$ 
        & $\mathcal{O}(N^2\cdot T \cdot L)$ 
        & $\mathcal{O}(K^T)$ 
        \\
        \Xhline{1pt}
    \end{tabular}
    }
    \caption{Theoretical comparison of complexities. RBN trades per-step computational FLOPs for parameter efficiency and an exponentially large compositional space independent of layer depth. * The RBN (top-1) is a variant that utilizes a top-$k$ activation as MoEs compared in App.\ref{sec:app:sparse_eval} that will effectively reduce computation.}
    \label{tab:complexity}
    \vspace{0.5cm}
\end{table}

\textbf{Parameter vs. Compute Decoupling.} As shown in Tab.\ref{tab:complexity}, traditional architectures (MLP, KAN) couple their parameter budget to depth $L$. MoE decouples capacity from compute, but its parameter budget still scales linearly with depth and expert count $E$. In stark contrast, RBN's parameter budget $\mathcal{O}(N^2 T K)$ is strictly independent of $L$. The computational cost scales as $\mathcal{O}(N^2TKL)$ due to the dynamic synthesis of $T$ basis functions from $K$ dictionary profiles at each step.

\textbf{Exponential Return on Computational Investment.} While the per-step FLOPs in RBN are amplified by a factor of $TK$ relative to a standard MLP, this computational investment yields a combinatorial expansion up to $K^T$ discrete routing configurations under Top-1 composition. Unlike RNNs, which apply a static monolithic transformation across steps ($\mathcal{O}(1)$ compositional space), RBN utilizes computation to navigate a vast, dynamic compositional space using a tiny parameter budget. Furthermore, if we utilize the top-$k$ activation as MoEs \citep{fedus2022switch}, i.e., RBN (top-1), the computation will be further reduced while maintaining the compositional space. The experiment is presented in App.\ref{sec:app:sparse_eval}.

\begin{table}[!t]
    \centering
    \small
    \resizebox{\linewidth}{!}{
    \begin{tabular}{lccccc}
        \Xhline{1pt}
        \textbf{Model}
        & \textbf{Param. (M)}
        & \textbf{FLOPs (G)}
        & \textbf{Throughput (img/s)}
        & \textbf{Latency (ms/batch)}
        \\
        \hline
        ViT-base
        & 85.88
        & 16.87
        & 20,010
        & 12.79
        \\
        Parameter-matched ViR ($L=8$)
        & 86.32
        & 14.86
        & 7,128
        & 35.91
        \\
        \Xhline{1pt}
    \end{tabular}
    }
    \caption{\textbf{Wall-clock efficiency under matched hardware settings.} Encoder-only measurements are conducted on two NVIDIA H100 80GB GPUs using BF16 precision, $224\times224$ inputs, and a global batch size of 256. Latency denotes the wall-clock time per global batch.}
    \label{tab:hardware_efficiency}
\end{table}

\textbf{Practical Hardware Efficiency.} We benchmark a parameter-matched Top-1 ViR and ViT-base under identical hardware to evaluate the wall-clock efficiency of the current RBN implementation. Evaluation settings use two NVIDIA H100 GPUs (80GB), BF16 precision, $224\times224$ inputs, and a global batch size of 256. As shown in Tab.\ref{tab:hardware_efficiency}, ViT-base achieves 20,010 images/s with 12.79 ms batch latency, whereas ViR at $L=8$ achieves 7,128 images/s with 35.91 ms latency, despite requiring fewer theoretical FLOPs (14.86G vs. 16.87G). Under the same 200-epoch MAE pre-training recipe, ViR requires 14.35 hours compared with 9.77 hours for ViT-base. These measurements show that the current implementation of dynamic functional synthesis is less hardware-efficient than the highly optimized dense operations in ViT, despite its favorable theoretical FLOP count. We have discussed this in the limitations (App.\ref{sec:app:futuredirection}).

\section{Complementary Strategies for Elastic Computation}\label{sec:app:elastic}
The decoupling of functional depth from parameter depth makes computation in RBN naturally adjustable without changing the shared parameterization. Several complementary strategies further turn this structural flexibility into \textbf{elastic computation}: stochastic depth sampling allows a single model to operate effectively across different inference depths, top-$k$ activation adjusts the computational cost of functional composition within each recursive step, and adaptive halting allocates different numbers of recursive steps to different inputs. These strategies vary computation across training depth, per-step composition, and input-dependent execution while preserving the same shared RBN parameter reservoir. These strategies are not required components of RBN, but optional mechanisms explored in our experiments: stochastic depth sampling is used in the test-time depth scaling analysis (Sec.\ref{sec:ablation}) and ViR pre-training (Sec.\ref{sec:application}), top-$k$ activation is adopted in ViR (Sec.\ref{sec:application}) and further examined through the sparse-composition ablation (App.\ref{sec:app:sparse_eval}), and adaptive halting is evaluated in the test-time depth adaptation analysis (Sec.\ref{sec:ablation}).

\subsection{Stochastic Depth Sampling} \label{sec:app:depth_sampling}
RBN exposes the recursive depth $L$ as a variable without additional transformation parameters. To train a shared RBN cell that remains effective across different recursive steps, we designed a stochastic depth sampling method, where a single depth is sampled for each mini-batch, and the shared cell is unrolled for the corresponding number of steps. This strategy allows the same parameter reservoir to be optimized under multiple functional depths, thus optimizing the representation in different unrolled depths. It has two sampling strategies in experiments.

\textbf{Uniform Depth Sampling.} It samples the unrolling depth from a discrete uniform distribution:
\begin{equation}
\begin{matrix}
    L_{\text{train}} \sim \mathcal{U}(L_{\min},L_{\max}),
\end{matrix}
    \label{equ:uniform_depth}
\end{equation}
where $\mathcal{U}(a,b)$ denotes the discrete uniform distribution over the integer set $\{a,a+1,\ldots,b\}$. Thus, every admissible recursive depth is sampled with equal probability. We use this strategy in the test-time depth scaling analyses (Sec.\ref{sec:ablation}), where we expose RBN uniformly to a prescribed depth range to examine its behavior when evaluated at different $L_{\mathrm{test}}$, including depths outside the training range.

\textbf{Curriculum Depth Sampling.} It smoothly expands the depth sampling interval as training progresses via a curriculum mechanism. For each batch at epoch $e$, the unrolling depth is uniformly sampled from a dynamically bounded interval: 
\begin{equation}
\begin{matrix}
    L_{\text{train}} \sim \mathcal{U}(L_{\text{min}}, L_{\text{up}}^{(e)}).
\end{matrix}
    \label{equ:curr}
\end{equation}
The dynamic upper bound $L_{\text{up}}^{(e)}$ grows linearly from minimum depth $L_{\text{min}}$ to the absolute maximum depth $L_{\text{max}}$ over the $E_{\text{curr}}$ curriculum epochs:
\begin{equation}
\begin{matrix}
    L_{\text{up}}^{(e)} = \lfloor L_{\text{min}} + (L_{\text{max}} - L_{\text{min}}) \cdot \min(1, \frac{e}{E_{\text{curr}}})\rfloor.
\end{matrix}
\end{equation}
This curriculum mechanism forces the Dynamic Composer to first master shallow, macroscopic functional mappings before progressively tackling deep, complex residual refinements. Ultimately, it enables the model to learn step-agnostic compositional rules, allowing the single pre-trained foundation model to be elastically unrolled to varying inference depths. We adopt this curriculum strategy for ViR pre-training (Sec.\ref{sec:application}) to improve the learned scaling ability.

\subsection{Top-$k$ Activation} \label{sec:app:sparse}
RBN is able to reduce the computational cost of dynamic composition through top-$k$ activation, analogous to sparse routing in MoEs \citep{fedus2022switch}. For each basis function $t$, the Dynamic Composer predicts a compositional state $\mathbf{s}_t^l\in\mathbb{R}^{K}$ over the $K$ candidate coefficient profiles at recursive step $l$. Top-$k$ activation retains the $k$ profiles with the highest scores and normalizes them over the selected set. The coefficient of the $t$-th basis function at recursive step $l$ is then synthesized as
\begin{equation}
\begin{matrix}
    \hat{s}_{j,t}^{l}=
    \begin{cases}
    \frac{s_{j,t}^{l}}{\sum_{m\in\mathcal{I}_{t,k}^{l}} s_{m,t}^{l}},
    & j\in\mathcal{I}_{t,k}^{l},
    \\
    0, 
    & \text{otherwise},
    \end{cases}
\end{matrix}
\end{equation}
where $\mathcal{I}_{t,k}^{l}$ is the indices of the top-$k$ profiles. Therefore, the synthesized coefficient is $c_{l,t}=\mathbf{w}_t^\top\hat{\mathbf{s}}_t^l$.

The sparsification is independently applied to the dictionary profiles of each basis function and does not alter the basis set or recursive unrolling mechanism. Setting $k=K$ recovers dense functional composition, while $k=1$ yields top-1 composition. For $k=1$, following Switch Transformer \citep{fedus2022switch}, we retain the original
softmax probability of the selected profile without the renormalization, allowing gradients to propagate through the routing weight. Accordingly, the dictionary-composition cost scales with the number of active profiles $k$ rather than the full dictionary size $K$. We analyze the computation-accuracy trade-off across values of $k$ in the additional ablation experiments (App.\ref{sec:app:sparse_eval}).

\subsection{Adaptive Halting}\label{sec:app:halting}
To make functional depth input-adaptive, an ACT-style halting mechanism \citep{graves2016adaptive,dehghaniuniversal} can be integrated into the recursive unrolling process of our RBNs. At each recursive step $l$, a lightweight halting head takes the current representation $\mathbf{h}^{l}$ and predicts a halting probability
\begin{equation}
\begin{matrix}
    p_l = \sigma_{\text{sigmoid}}(g(\mathbf{h}^{l})),
\end{matrix}
\end{equation}
where $g(\cdot)$ denotes the learnable halting head and $\sigma_{\text{sigmoid}}(\cdot)$ is the sigmoid function. Following ACT, recursive computation terminates once the accumulated halting probability reaches the prescribed threshold, or when the maximum depth $L_{\max}$ is reached. The halting module is jointly optimized with RBN using the standard ACT ponder loss,
\begin{equation}
\begin{matrix}
    \mathcal{L}=\mathcal{L}_{\mathrm{task}}+\lambda_{\mathrm{ponder}}\mathcal{L}_{\mathrm{ponder}},
\end{matrix}
\end{equation}
which balances task performance against the amount of recursive computation. Importantly, adaptive halting does not modify the shared RBN cell or introduce step-specific transformation parameters; it only determines how many functional transformation steps are executed for each input. Therefore, RBN converts functional depth from a manually controlled inference variable into an input-adaptive execution variable. In our test-time depth adaptation analysis, we set $L_{\max}=24$ and $\lambda_{\mathrm{ponder}}=0.001$ (Sec.\ref{sec:ablation}).

\section{Detailed Architecture and Experimental Setups}
\label{sec:app:setup}
In this section, we provide comprehensive formulations, architectural specifications, and hyper-parameter configurations to ensure the full reproducibility of our empirical studies.

\subsection{Formulations of the Octagon Benchmark}\label{sec:app:octagon}
As shown in Fig.\ref{fig:octagon}a, the Octagon benchmark defines a spatially heterogeneous target function $F: [-1,1]^2 \rightarrow \mathbb{R}$ over eight disjoint angular regions partitioned via polar coordinates $(r, \theta)$, where $r = \sqrt{x_1^2 + x_2^2}$ and $\theta = \text{atan2}(x_2, x_1) \in [-\pi, \pi]$:
\begin{equation}
\begin{matrix}
    F(x_1, x_2) =
\begin{cases}
    \sin(20\pi x_1) \cos(20\pi x_2), & \theta \in [0, \frac{\pi}{4}) \quad (\mathcal{R}_1) \\
    \sin(12\pi x_1 x_2), & \theta \in [\frac{\pi}{4}, \frac{\pi}{2}) \quad (\mathcal{R}_2) \\
    \sin(16\pi u) \operatorname{sgn}(\cos(10\pi v)), & \theta \in [\frac{\pi}{2}, \frac{3\pi}{4}) \quad (\mathcal{R}_3) \\
    2 e^{-4r} \cos(6\pi r), & \theta \in [\frac{3\pi}{4}, \pi] \quad (\mathcal{R}_4) \\
    \operatorname{sgn}(x_1 x_2 - 0.15) |x_1 x_2|^{0.4}, & \theta \in [-\pi, -\frac{3\pi}{4}) \quad (\mathcal{R}_5) \\
    (-1)^{\lfloor 7x_1 \rfloor + \lfloor 7x_2 \rfloor}, & \theta \in [-\frac{3\pi}{4}, -\frac{\pi}{2}) \quad (\mathcal{R}_6) \\
    e^{-3r^2} \sin(10\pi x_1) \cos(10\pi x_2), & \theta \in [-\frac{\pi}{2}, -\frac{\pi}{4}) \quad (\mathcal{R}_7) \\
    3x_1^2 x_2 - x_2^3, & \theta \in [-\frac{\pi}{4}, 0) \quad (\mathcal{R}_8)
\end{cases}
\end{matrix}
\end{equation}
where $u = \frac{\sqrt{2}}{2}(x_1 + x_2)$ and $v = \frac{\sqrt{2}}{2} (x_1 - x_2)$ in $\mathcal{R}_3$ denote coordinates under a $45^\circ$ rotation. Each region is designed to expose a distinct approximation-theoretic challenge:
\begin{itemize}[leftmargin=*]
    \item $\mathcal{R}_1$: Axis-aligned high-frequency oscillations ($20\pi$), targeting the spectral bias of smooth function approximators that struggle to represent rapidly varying patterns along coordinate directions.
    \item $\mathcal{R}_2$: Non-separable multiplicative interaction $\sin(12\pi x_1 x_2)$, which cannot be decomposed into a sum $f(x_1) + g(x_2)$, challenging architectures that rely on additive univariate decompositions.
    \item $\mathcal{R}_3$: Rotated high-frequency oscillations combined with sign discontinuities, compounding the spectral bias challenge with non-axis-aligned structure and hard boundaries.
    \item $\mathcal{R}_4$: Radially decaying oscillations $2e^{-4r}\cos(6\pi r)$, requiring simultaneous modeling of a smooth 
    global envelope and local high-frequency variation as a function of radius.
    \item $\mathcal{R}_5$: Hyperbolic discontinuity combined with a fractional power law $|x_1 x_2|^{0.4}$, introducing a sign boundary defined by the hyperbola $x_1 x_2 = 0.15$ alongside non-integer exponent nonlinearity.
    \item $\mathcal{R}_6$: High-frequency checkerboard pattern defined by the parity of $\lfloor 7x_1 \rfloor + \lfloor 7x_2 \rfloor$, producing axis-aligned discontinuities at a spatial frequency of 7, which is particularly hostile to smooth basis approximators.
    \item $\mathcal{R}_7$: Gabor-modulated envelope $e^{-3r^2}\sin(10\pi x_1)\cos(10\pi x_2)$, combining a radially decaying Gaussian with high-frequency sinusoidal modulation, requiring localized nonlinear basis functions to capture the amplitude decay.
    \item $\mathcal{R}_8$: Pure polynomial cross-term $3x_1^2 x_2-x_2^3$, which corresponds to the imaginary part of $(x_1 + ix_2)^3$ 
    and contains no separable univariate components.
\end{itemize}
Together, these eight regions are coupled into a single piecewise function $F$ defined over a compact 2D domain, creating a unified approximation target that is locally heterogeneous in both smoothness and functional form within each region. This design ensures that no single inductive bias or architectural prior can uniformly address all regions simultaneously, making the benchmark a sensitive diagnostic of a model's functional coverage across diverse approximation-theoretic challenges.

\subsection{Configurations in Toy Study}
\label{sec:app:toystudy_details}
We provide additional implementation details for the Octagon benchmark to supplement the experimental settings described in Sec.\ref{sec:toystudy}.

\textbf{Baseline Architectures, Configurations, and Scaling Sweep} To map the parameter expressivity (Fig.\ref{fig:scale}), we evaluate all architectures across functional depths $L \in \{2, 4, 12\}$ and exponentially scale their hidden feature widths ($N$). This exhaustive grid search ensures that RBN's performance advantages stem from structural superiority rather than insufficient baseline scaling. The specific architectural implementations and capacity alignment strategies are as follows:
\begin{itemize}[leftmargin=*]
    \item \textit{MLP \citep{lecun2015deep}} represents the standard paradigm of static parameter stacking. Our implementation utilizes dense linear projections with Sigmoid Linear Unit (SiLU) activations.
    \item \textit{RNN \citep{sherstinsky2020fundamentals}} represents the conventional weight-sharing recursive model. It unrolls a single shared hidden state transition, $h_t = \text{Tanh}(\mathbf{W}_x\,x_t + \mathbf{W}_h\,h_{t-1})$. To maximize its representation power, we augment the standard RNN with residual connections across steps and inject a learnable depth embedding into the input at each step, matching the contextual awareness of RBN. Despite these enhancements, it applies the exact same monolithic weight matrices at each depth.
    \item \textit{KAN \citep{liukan}} represents the basis-driven models. Each KAN layer computes the sum of a base linear projection (with SiLU) and a parameterized B-spline transformation. To ensure strict equivalence with RBN's basis capacity, the KAN baseline is instantiated with an identical grid resolution (9 grid points) and spline order ($k=3$), yielding an equivalent basis size of $T=12$.
    \item \textit{MoE \citep{fedus2022switch}} represents the conditional computation models. To mirror the dictionary size ($K=8$) of our RBN, the MoE baseline is configured with $E=8$ distinct linear experts per layer. It employs a noisy Top-$2$ routing mechanism, injecting Gaussian noise into the router logits during training to encourage exploration. To prevent routing collapse, its optimization is augmented with a routing load-balancing auxiliary loss.
\end{itemize}
Specifically, to generate the comprehensive capacity scaling curves, we independently scale the hidden feature widths $N$ for each architecture. This capacity-alignment strategy ensures that models with fundamentally different parameter densities (e.g., dense MLPs vs. basis-expanded KANs) are evaluated under equivalent parameter budgets and FLOPs, spanning a spectrum from highly compressed to heavily over-parameterized regimes. The detailed optimization settings and scaling strategies are summarized in Tab.\ref{tab:toy_hyper}.
\begin{table}[h]
    \centering
    \small
    \begin{tabular}{ll}
        \Xhline{1pt}
        \textbf{Hyperparameter} 
        & \textbf{Value} \\
        \hline
        Optimizer 
        & AdamW \citep{loshchilovdecoupled}
        \\
        Peak learning rate 
        & $1\times10^{-3}$ 
        \\
        Weight decay 
        & $1\times10^{-5}$ 
        \\
        Batch size 
        & $2048$ 
        \\
        Learning rate schedule 
        & Cosine annealing
        \\
        Training epochs 
        & $1800$ 
        \\
        Loss function 
        & Mean Squared Error (MSE)
        \\
        \hline
        Functional depths sweep ($L$) 
        & $\{2, 4, 12\}$
        \\
        Feature widths sweep ($N$) 
        & $\{16, 32, 64, 128, 256, 512, 1024\}$ for RBN
        \\
        \hline
        RBN basis size ($T$) 
        & $12$ (9 grid points + 3 spline orders)
        \\
        RBN dictionary size ($K$) 
        & $8$
        \\
        \Xhline{1pt}
    \end{tabular}
    \caption{\textbf{Training Hyper-parameters for the Octagon Benchmark.} Most optimization settings are shared across all architectures to prevent confounding factors, but the hidden feature widths ($N$) are independently scaled for each model to ensure a fair and rigorous capacity comparison under aligned parameter budgets.}
    \label{tab:toy_hyper}
    \vspace{0.5cm}
\end{table}

\textbf{Optimization and Stability.} 
While all models are optimized via Mean Squared Error (MSE), their regularization requirements differ significantly. RBN maintains routing stability naturally through its Dynamic Composer and is optimized purely via MSE. Conversely, as noted above, the MoE baseline suffers from severe routing collapse on this piecewise fitting task and strictly requires the auxiliary load-balancing loss ($\lambda_{\mathrm{aux}} = 0.01$) to remain competitive. Finally, to rigorously test the inherent forward and backward stability of these recursive mechanisms, we do not apply any gradient clipping. This allows all models to optimize freely, exposing the true vanishing or exploding gradient behaviors inherent to their specific depth scaling. All Octagon benchmark experiments were conducted on a single NVIDIA A100 GPU (40GB memory).

\subsection{Visual RBN architecture}\label{sec:app:arch}
\begin{figure}[!t]
    \centering
    \includegraphics[width=\linewidth]{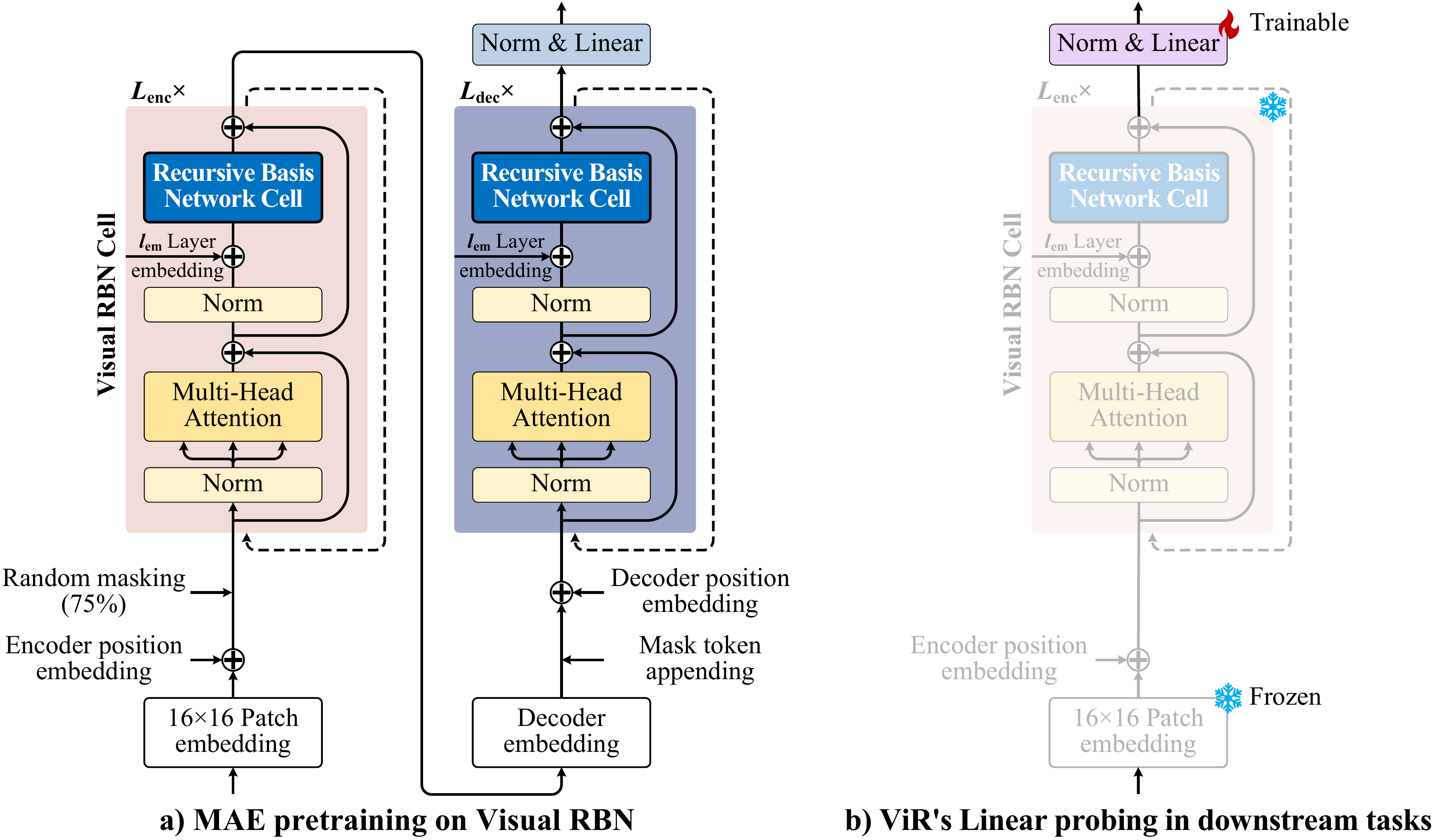}
    \caption{\textbf{Visual RBN (ViR) for MAE Pre-training and Linear Probing.} \textbf{a)} The encoder and decoder each consist of a single shared ViR Cell which comprises a Multi-Head Self-Attention and a RBN cell, and the ViR Cells are recursively unrolled for $L_{\text{enc}}$ and $L_{\text{dec}}$ steps with a layer embedding injected at each step. The $L_{\text{enc}}$ is sampled stochastically during training ($L_{\text{enc}} \sim \mathcal{U}(L_{\mathrm{min}}, L_{\mathrm{max}})$) to learn depth scaling ability. \textbf{b)} For downstream evaluation, the encoder is frozen and a linear classifier is trained on top of the learned representations at varying inference depths.}
    \label{fig:app:ViR}
\end{figure}

Building upon the RBN architecture described in Sec.\ref{sec:RBN_arch}, we instantiate \textbf{Visual RBN (ViR)} for vision representation learning under the MAE~\citep{he2022masked} (Fig.\ref{fig:app:ViR}). The key design principle is to replace the conventional stack of $L$ independent Transformer blocks with a single shared ViR Cell that is recursively unrolled for $L$ steps, realizing parameter-free depth scaling in the high-dimensional vision domain. 

\textbf{ViR Cell} Each ViR Cell consists of two sub-modules connected via residual streams with pre-norm layer normalization: \textbf{1)} a standard Multi-Head Self-Attention (MHSA) module that captures global spatial dependencies among tokenized patches, and \textbf{2)} an RBN cell that replaces the original Feed-Forward Network (FFN) in Transformers \citep{vaswani2017attention}, synthesizing functional transformations via dynamic basis composition over parameterized B-spline bases. For computational efficiency, ViR Cell utilizes a top-1 activation strategy (as in MoEs \citep{fedus2022switch}, App.\ref{sec:app:sparse}), activating only the most relevant candidate profile per basis. To enable distinct functional transformations at each recursive step under shared parameters, a layer embedding $l_{\mathrm{em}}$ is injected into the ViR Cell input at step $l$, conditioning the Dynamic Composer on the current depth index, consistent with the recursive unrolling formulation in Eq.\ref{equ:rbn}. The forward pass at step $l$ is:
\begin{equation}
    \begin{aligned}
        \mathbf{h} &= \mathbf{x} + \text{MHSA}(\text{Norm}(\mathbf{x})), \\
        \mathbf{x}' &= \mathbf{h} + \text{RBN}(\text{Norm}(\mathbf{h}) + 
        l_\mathrm{em}).
    \end{aligned}
\end{equation}

\textbf{ViR Encoder in MAE} Images are divided into $16\times16$ patches, linearly projected to $D$-dimensional tokens, and augmented with fixed sinusoidal position embeddings~\citep{he2022masked}. During pre-training, $75\%$ of patch tokens are randomly masked and discarded. The remaining visible tokens together with a \texttt{[CLS]} token are processed by the shared ViR Cell unrolled for $L_{\text{enc}}$ steps, followed by a layer normalization. To enable elastic computation, the ViR Encoder is trained with the stochastic depth sampling strategy. This forces the ViR Cell to learn depth-agnostic compositional rules rather than overfitting to a specific depth, enabling unrolling for varying depths in downstream tasks. 

\textbf{ViR Decoder in MAE} The decoder is an independent lightweight ViR Cell with a smaller embedding dimension and dictionary size, decoupled from the encoder. The encoder output is projected to the decoder dimension, mask tokens are appended, and decoder position embeddings are added. The decoder ViR cell is unrolled for a fixed $L_{\text{dec}}$ steps, followed by a linear prediction head that reconstructs the normalized pixel values of masked patches.

\begin{table}[h]
    \centering
    \small
    \begin{tabular}{lcccccccc}
        \toprule
        Model & $N_{\mathrm{enc}}$ & $L_{\text{enc}}$ & $H$ & $T$ & $K$ & 
        $N_{\text{dec}}$ & $L_{\text{dec}}$ & Param. (M) \\
        \midrule
        ViT-tiny  & 192 & 12 & 3 & -- & -- & 128 & 8 & 5.54 \\
        ViT-base  & 768 & 12 & 12 & -- & -- & 512 & 8 & 85.88 \\
        ViT-large & 1024 & 24 & 16 & -- & -- & 512 & 8 & 303.40 \\
        \midrule
        ViR  & 768  & $L_{\text{enc}}\in[1,8]$  & 12  & 12 & 18 & 256  & 2 & 130.95 \\
        \bottomrule
    \end{tabular}
    \caption{ViR and MAE-ViT model configurations. $N_{\mathrm{enc}}$: encoder embedding dimension (feature width), $L_{\text{enc}}$: encoder unrolling steps (depth), $H$: attention heads, $T$: basis size, $K$: dictionary size, $N_{\mathrm{dec}}$: decoder embedding dimension (feature width), $L_{\text{dec}}$: decoder unrolling steps (depth). The ViR model utilizes elastic unrolling ($L_{\text{enc}} \in [1,8]$) rather than a fixed layer count.}
    \label{tab:app:viRBN_config}
    \vspace{0.5cm}
\end{table}
\textbf{Model Details.} Tab.\ref{tab:app:viRBN_config} summarizes the architectural hyper-parameters for the MAE-ViT baselines and our proposed ViR model. The architectural configurations of ViR are designed around two core principles to operationalize the elastic computation paradigm: \textbf{1)} \textit{Unified Parameter Reservoir:} Unlike standard scaling laws that mandate instantiating discrete models to match different computational budgets (e.g., Tiny, Base, Large), we deploy a \textbf{single foundation model} with a fixed budget of 130.95M parameters. By recursively sharing the ViR Cell, we eliminate the need for layer-wise parameter inflation (i.e., stacking independent FFN layers). This allows the network to maintain a high-capacity embedding dimension ($N_{\mathrm{enc}}=768$) while relying on dynamic functional synthesis, rather than parameter bloat, to handle varying task complexities. \textbf{2)} \textit{Elastic Compute via Dynamic Unrolling:} We transition the encoder depth $L_{\text{enc}}$ from a rigid architectural constraint into an elastic inference variable ($L_{\text{enc}} \in [1, 8]$) with the curriculum mechanism (Eq.\ref{equ:curr} with $E_{\text{curr}}$=80, App.\ref{sec:app:depth_sampling}). The basis size ($T=12$) and dictionary size ($K=18$) are set to enlarge the $\mathcal{O}(K^T)$ compositional space while preserving computational efficiency (FLOPs). Furthermore, consistent with the MAE design philosophy \citep{he2022masked}, the decoder is intentionally kept lightweight ($N_{\text{dec}}=256$, fixed shallow unrolling $L_{\text{dec}}=2$). This architectural asymmetry enables the heavy representational burden to remain on the dynamically unrolled encoder, while the decoder handles pixel reconstruction.

\subsection{Configurations in Application Experiment}
\label{sec:app:capstudy_details}
For reproducibility and a fair comparison, we adhere to the Masked Autoencoder (MAE) \citep{he2022masked} training recipe without architecture-specific hyper-parameter tuning. This enables any performance gains to be attributable to our proposed functional synthesis.

\textbf{Datasets} We utilize ImageNet-100 (IN-100) \citep{tian2020contrastive}, a widely adopted 100-class subset of ImageNet-1K comprising approximately $130,000$ training images and $5,000$ validation images, as a computationally efficient proxy for self-supervised pre-training. To assess the quality and transferability of the learned representations, we evaluate the pre-trained models on four distinct image classification benchmarks: \textbf{1)} IN-100 for in-domain generalization; \textbf{2)} SUN-397 \citep{xiao2010sun} ($19,850$ training and $19,850$ testing images across 397 classes) for cross-domain scene recognition; \textbf{3)} CIFAR-100 \citep{krizhevsky2009learning} ($50,000$ training and $10,000$ testing images across 100 classes) to test robustness on low-resolution images; and \textbf{4)} Food-101 \citep{bossard2014food} ($75,750$ training and $25,250$ testing images across 101 classes) for fine-grained visual categorization.

\textbf{Evaluation Protocols} Following self-supervised learning practices, we adopt Linear Probing as our evaluation protocol. After pre-training, the weights of the ViR encoder cell are frozen. We extract the class-token features from the final encoder step at specific inference unrolling depths (e.g., $L \in \{1, 2, 4, 8\}$) and train a single linear classifier from scratch on the downstream training sets. Performance is reported using Top-1 and Top-5 accuracy metrics on the respective validation sets, isolating the quality of the raw representations synthesized at different compute budgets.

\textbf{Hyperparameter Settings} During pre-training, the ViR encoder and decoder cells are unrolled for $L_{\text{enc}}$ and $L_{\text{dec}}$ steps, matching the architectural configurations (Tab.\ref{tab:app:viRBN_config}). For each batch, the encoder unrolling depth is uniformly sampled: $L_{\text{enc}} \sim \mathcal{U}(1, 8)$ via the stochastic depth sampling. We adhere to the MAE \citep{he2022masked} recipe without architecture-specific tuning. Models are trained from scratch for $200$ epochs with a patch size of $16 \times 16$ and a $75\%$ mask ratio. Pre-training hyper-parameters are summarized in Tab.\ref{tab:hyper_pretrain}. For downstream linear probing, the linear classifiers are trained using the LARS optimizer with a batch size of $1024$, a cosine learning rate decay, and $10$ epochs of warmup.

\begin{table}
    \centering
    \small
    \begin{tabular}{ll}
        \Xhline{1pt}
        \textbf{Hyperparameter} 
        & \textbf{Value} 
        \\
        \hline
        Optimizer 
        & AdamW \citep{loshchilovdecoupled}
        \\
        Base learning rate 
        & $1\times10^{-4}$ 
        \\
        Weight decay 
        & $1\times10^{-6}$ 
        \\
        Optimizer momentum 
        & $\beta_1, \beta_2 = 0.9, 0.999$ 
        \\
        Batch size 
        & $256$ 
        \\
        Learning rate schedule 
        & Cosine decay
        \\
        Warmup epochs 
        & $10$ 
        \\
        Training epochs 
        & $200$ 
        \\
        Augmentation 
        & RandomResizedCrop ($[0.2, 1.0]$), RandomHorizontalFlip
        \\
        \Xhline{1pt}
    \end{tabular}
    \caption{Pre-training hyper-parameters for ViR under the MAE framework.}
    \label{tab:hyper_pretrain}
\end{table}

\textbf{Comparison Setup.} To establish a rigorous baseline, we benchmark our \textbf{single ViR foundation model} against three standard Vision Transformers (MAE-ViT) \citep{dosovitskiyimage} of varying discrete capacities: Tiny (1.08G FLOPs), Base (16.87G FLOPs), and Large (59.70G FLOPs). To eliminate confounding factors from training duration, all three MAE-ViT baselines are re-trained from scratch under the exact same MAE recipe as our ViR model. Crucially, our comparison abandons the traditional ``parameter-matching'' paradigm. Instead, we evaluate the elastic compute-to-accuracy trade-off. During downstream evaluation, the identically pre-trained ViR model is elastically unrolled to varying inference depths ($L \in \{1, 2, 4, 8\}$). We then compare the performance of these specific ViR inference unrollings against the discretely sized ViT models at comparable FLOP budgets. This perfectly controlled setup enables the observed performance gains to be attributable to the structural advantages of our functional synthesis rather than layer-wise parameter inflation. All pre-training was conducted on two NVIDIA H100 GPUs (80GB memory each). Downstream linear probing evaluations were conducted on a single NVIDIA A100 GPU (40GB memory).

\section{Additional Experiments and Ablations}\label{sec:app:exp}
\subsection{Extensive Functional Approximation}\label{sec:app:more_function}
To supplement the Octagon Benchmark presented in the manuscript (Sec.\ref{sec:toystudy}), we evaluate the approximation capabilities of RBN across a broader and more rigorous set of 16 mathematical functions. As detailed in Tab.\ref{tab:extensive_benchmark}, this extended benchmark is structured into four topological challenges: discontinuous topologies, localized and multi-scale oscillations, spatial heterogeneity, and high-dimensional spaces. All models are evaluated under identical conditions, including a fixed functional depth ($L=4$), consistent optimization settings (AdamW), and a similar parameter budget, ensuring a fair comparison of their expressivity. The empirical results reveal several key insights into the advantages of our functional synthesis:

\begin{table}[!t]
    \centering
    \small
    \resizebox{\linewidth}{!}
    {
    \begin{tabular}{llccccc}
        \Xhline{1pt}
        \textbf{Name} 
        & \textbf{Functions / Source} 
        & \textbf{MLP}
        & \textbf{KAN} 
        & \textbf{MoE} 
        & \textbf{RNN} 
        & \textbf{RBN (ours)} 
        \\
        \hline
        \multicolumn{7}{l}{\cellcolor{gray!10}\textit{\textbf{1. Discontinuous Topologies}}} 
        \\
        \hline
        Absolute Kink 
        & $|x| \cdot \cos(5\pi x)$ 
        & $8.46\times10^{-3}$
        & $2.42\times10^{-4}$
        & $4.12\times10^{-1}$
        & $2.61\times10^{-1}$
        & $\mathbf{1.10\times10^{-4}}$
        \\
        Sign Square Wave 
        & $\mathrm{sgn}(\sin(10\pi x))$ 
        & $6.45\times10^{-1}$
        & $\mathbf{5.68\times10^{-2}}$
        & $9.88\times10^{-1}$
        & $8.76\times10^{-1}$
        & $7.32\times10^{-2}$
        \\
        Clipped Sine
        & $\max(\sin(8\pi x), 0)$
        & $9.37\times10^{-2}$
        & $1.76\times10^{-3}$
        & $3.72\times10^{-1}$
        & $3.00\times10^{-1}$
        & $\mathbf{9.26\times10^{-4}}$
        \\
        Sawtooth Wave 
        & $x - \lfloor x + 0.5 \rfloor$
        & $3.24\times10^{-2}$
        & $1.30\times10^{-2}$
        & $6.33\times10^{-2}$
        & $2.35\times10^{-2}$
        & $\mathbf{9.25\times10^{-3}}$
        \\
        \hline
        \multicolumn{7}{l}{\cellcolor{gray!10}\textit{\textbf{2. Localized and Multi-scale Oscillations}}} \\
        \hline
        Quadratic Chirp 
        & $\sin(20\pi x^2)$ 
        & $4.41\times10^{-1}$
        & $6.74\times10^{-3}$
        & $6.68\times10^{-1}$
        & $5.53\times10^{-1}$
        & $\mathbf{5.56\times10^{-3}}$
        \\
        Damped High-Freq
        & $e^{-3|x|}\sin(40\pi x)$ 
        & $2.86\times10^{-1}$
        & $1.19\times10^{-2}$
        & $2.85\times10^{-1}$
        & $2.86\times10^{-1}$
        & $\mathbf{4.72\times10^{-3}}$
        \\
        Nested Multi-scale 
        & $\sin(5\pi x + 0.5 \cos(30\pi x))$ 
        & $2.38\times10^{-1}$
        & $2.89\times10^{-3}$
        & $6.83\times10^{-1}$
        & $3.79\times10^{-1}$
        & $\mathbf{1.41\times10^{-3}}$
        \\
        Localized Spike
        & $e^{-100x^2} + 0.1 \sin(4\pi x)$ 
        & $4.94\times10^{-4}$
        & $1.24\times10^{-4}$
        & $1.36\times10^{-1}$
        & $8.44\times10^{-3}$
        & $\mathbf{4.41\times10^{-5}}$
        \\
        \hline
        \multicolumn{7}{l}{\cellcolor{gray!10}\textit{\textbf{3. Spatial Heterogeneity}}} \\
        \hline
        1D Piecewise Freq 
        & $\begin{cases} \sin(4\pi x), &x < 0 \\ \sin(20\pi x), &x \ge 0 \end{cases}$ 
        & $4.18\times10^{-1}$
        & $4.06\times10^{-3}$
        & $6.91\times10^{-1}$
        & $4.73\times10^{-1}$
        & $\mathbf{1.31\times10^{-3}}$
        \\
        2D Smooth-Osc Boundary 
        & $\begin{cases} \cos(10\pi x_1) \cos(10\pi x_2), & x_1 < 0 \\ x_1^2 - x_2^2, & x_1 \ge 0 \end{cases}$ 
        & $3.52\times10^{-1}$
        & $1.50\times10^{-1}$
        & $3.85\times10^{-1}$
        & $3.52\times10^{-1}$
        & $\mathbf{5.34\times10^{-2}}$
        \\
        2D Concentric Ripples 
        & $\sin(15\pi \sqrt{x_1^2 + x_2^2}) e^{-(x_1^2 + x_2^2)}$ 
        & $4.17\times10^{-1}$
        & $2.83\times10^{-1}$
        & $4.16\times10^{-1}$
        & $4.17\times10^{-1}$
        & $\mathbf{6.59\times10^{-2}}$
        \\
        Localized Noise Patch 
        & $x_1 + x_2 + \mathbb{I}_{|x_1|<0.5, |x_2|<0.5} \cdot 0.2\sin(50\pi x_1)$ 
        & $7.01\times10^{-2}$
        & $7.02\times10^{-2}$
        & $7.10\times10^{-2}$
        & $7.16\times10^{-2}$
        & $\mathbf{1.83\times10^{-2}}$
        \\
        \hline
        \multicolumn{7}{l}{\cellcolor{gray!10}\textit{\textbf{4. High-Dimensional Topologies ($d=50$)}}} \\
        \hline
        High-D Additive Smooth
        & $\frac{1}{d} \sum_{i=1}^d \sin(\pi x_i)$ 
        & $6.38\times10^{-2}$
        & $7.47\times10^{-4}$
        & $6.51\times10^{-2}$
        & $6.38\times10^{-2}$
        & $\mathbf{5.46\times10^{-4}}$
        \\
        High-D Ridge Function 
        &$\cos( 2\pi( \frac{1}{d} \sum_{i=1}^d x_i))$
        & $8.59\times10^{-3}$
        & $1.47\times10^{-2}$
        & $2.89\times10^{-2}$
        & $2.58\times10^{-2}$
        & $\mathbf{4.03\times10^{-3}}$
        \\
        Sparse Interaction 
        & $\sin(\pi x_1 x_2) + \cos(\pi x_3 x_4) + \frac{1}{d-4} \sum_{i=5}^d x_i$
        & $3.06\times10^{-1}$
        & $3.27\times10^{-2}$
        & $3.47\times10^{-1}$
        & $5.13\times10^{-1}$
        & $\mathbf{2.49\times10^{-2}}$
        \\
        High-D Isotropic Gaussian 
        & $e^{( -\frac{5}{d} \sum_{i=1}^d x_i^2)}$
        & $3.62\times10^{-2}$
        & $6.51\times10^{-4}$
        & $3.99\times10^{-2}$
        & $4.07\times10^{-2}$
        & $\mathbf{3.68\times10^{-4}}$
        \\
        \Xhline{1pt}
    \end{tabular}
    }
    \caption{\textbf{Extensive Functional Approximation across Different Topologies.} Performance comparison across four challenging functional categories: discontinuous, multi-scale, spatially heterogeneous, and high-dimensional topologies. All models share a consistent functional depth ($L=4$) with similar parameter size and are optimized via AdamW for a fair assessment of structural expressivity. The evaluation metric is the RMSE, where a lower value means better approximation fidelity.}
    \label{tab:extensive_benchmark}
\end{table}
\textbf{1)} \textit{Modeling Discontinuous Topologies.} Traditional baselines impose global smoothness priors, causing them to fail at sharp boundaries (e.g., Sign Square Wave) \citep{sitzmann2020implicit}. While KANs \citep{liukan} improve upon this via local B-splines, their performance still degrades at severe discontinuities (e.g., Sawtooth Wave) due to static parameters. In contrast, RBN achieves the lowest RMSE on 3 of 4 discontinuous functions, outperforming baselines by orders of magnitude (e.g., $1.10\times10^{-4}$ on Absolute Kink). By dynamically predicting compositional states, RBN specializes step-like bases where the topology demands it.

\textbf{2)} \textit{Adapting Spectral Bias in Multi-Scale Oscillations.} When modeling localized and multi-scale oscillations, standard dense networks suffer from severe spectral bias \citep{rahaman2019spectral}, favoring macroscopic trends while failing to resolve nested high frequencies (e.g., Nested Multi-scale) \citep{tancik2020fourier}. RBN overcomes this frequency entanglement. By allowing the Dynamic Composer to activate specialized oscillatory bases on demand, RBN accurately captures localized spikes and damped high-frequency vibrations that elude static architectures.

\textbf{3)} \textit{Navigating Spatial Heterogeneity.} When governing dynamics fundamentally shift across spatial domains (e.g., 2D Smooth-Osc Boundary), MLPs and monolithic MoEs struggle with catastrophic interference \citep{jacobs1991adaptive}, attempting to fit conflicting topologies with a shared set of static weights. RBN's Dynamic Composer shifts the composing probabilities based on input coordinates, synthesizing different functional spaces tailored to the local topological region without suffering from cross-region interference.

\textbf{4)} \textit{Robustness in High-Dimensional Manifolds.} Scaling approximation to $d=50$ will introduce the curse of dimensionality \citep{bellman1966dynamic}, where dense architectures succumb to background noise and variance explosion. RBN excels in identifying low-rank structures and isolating targeted features from massive linear backgrounds (e.g., achieving $2.49\times10^{-2}$ on Sparse Interaction, compared to MLP's $3.06\times10^{-1}$). RBN preserves its high fidelity even in highly sparse high-dimensional spaces.

This evaluation verifies that RBN is not merely memorizing data, but learning a highly adaptive and combinatorial representation space. It demonstrates that the compositional space scales robustly across varying topological complexities, allowing RBN to flexibly synthesize diverse functional topologies beyond the capacity of static parameter allocation paradigms.

\subsection{Implicit Neural Representations for Scientific Computing}
To validate the capacity of RBN for modeling complex physical manifolds, we evaluate our architecture on the PDEBench dataset \citep{takamoto2022pdebench} in implicit neural representations for scientific computing \citep{van2023ai}. Instead of employing highly engineered Neural Operators, we adopt the continuous coordinate-based network paradigm. This approach, which serves as the foundational backbone for Physics-Informed Neural Networks (PINNs) \citep{cuomo2022scientific}, tasks the model to map continuous spatiotemporal coordinates to the corresponding physical fields, i.e., $f: (t, \mathbf{x}) \rightarrow u$. Therefore, we can compare RBN against standard baselines under purely data-driven training conditions. 

\textbf{Experimental Setup.} We select three challenging physical systems characterized by distinct topological difficulties:
\begin{itemize}[leftmargin=*]
    \item \textbf{1D Burgers' Equation ($\nu=0.001$):} Features extreme physical singularities where smooth waves collapse into sharp, non-differentiable shockwaves.
    \item \textbf{2D Diffusion-Reaction (Diff-React):} Features highly chaotic, multi-scale Turing patterns driven by non-linear chemical kinetics, testing the model's capacity for localized high-frequency spatial heterogeneity.
    \item \textbf{2D Shallow Water Equation (SWE):} Features complex radial wave reflections, interference, and surface elevation interactions in a 2D spatial domain.
\end{itemize}
We compare PINN-RBN against PINN-MLP (the default baseline) and PINN-KAN. Evaluation metrics include Root Mean Square Error (RMSE) and Normalized RMSE (nRMSE).

\begin{table}[!t]
    \centering
    \small
    \resizebox{\linewidth}{!}
    {
    \begin{tabular}{lcccccccc}
        \Xhline{1pt}
        \multirow{2}{*}{\textbf{PDE} \citep{takamoto2022pdebench}}
        & \multicolumn{2}{c}{\textbf{PINN-MLP}}
        & \multicolumn{2}{c}{\textbf{PINN-KAN}}
        & \multicolumn{2}{c}{\textbf{PINN-RBN (ours)}}
        \\
        & RMSE
        & nRMSE
        & RMSE
        & nRMSE
        & RMSE
        & nRMSE
        \\
        \hline
       \textbf{1D Burgers'}
        & $3.32\times10^{-1}$
        & $5.96\times10^{-1}$
        & $8.31\times10^{-2}$
        & $1.39\times10^{-1}$
        & $\mathbf{7.96\times10^{-2}}$
        & $\mathbf{1.32\times10^{-1}}$
        \\
        \textbf{2D Diff-React}   
        & $1.97\times10^{-1}$
        & $1.51\times10^{+0}$     
        & $1.98\times10^{-1}$
        & $1.53\times10^{+0}$
        & $\mathbf{1.34\times10^{-1}}$
        & $\mathbf{1.01\times10^{+0}}$
        \\
        \textbf{2D SWE}
        & $1.39\times10^{-2}$
        & $1.34\times10^{-2}$
        & $6.76\times10^{-3}$
        & $6.50\times10^{-3}$
        & $\mathbf{5.63\times10^{-3}}$
        & $\mathbf{5.42\times10^{-3}}$
        \\
        \Xhline{1pt}
    \end{tabular}
    }
    \caption{\textbf{Implicit Neural Representations for Scientific Computing.} Performance comparison of coordinate-based network backbones on PDEBench \citep{takamoto2022pdebench}, including 1D Burgers' Equation $\nu=0.001$ (Burgers'), 2D Diffusion-Reaction Equation (Diff-React), 2D Shallow Water Equation (SWE). We evaluate the raw topological expressivity of different network primitives by mapping continuous spatiotemporal coordinates to the physical field. Evaluation metrics are RMSE and Normalized RMSE (nRMSE) that lower score means better.}
    \label{tab:app:INR}
\end{table}
\textbf{Results and Analysis.} As demonstrated in Tab.\ref{tab:app:INR}, PINN-RBN consistently outperforms standard baseline architectures across all physical systems. Classical MLPs inherently suffer from spectral bias, leading to severe over-smoothing at shockwave boundaries (e.g., yielding a high RMSE of $3.32\times10^{-1}$ on 1D Burgers') and failing to capture fine-grained wave interactions. While KANs mitigate this issue partially via local B-splines (significantly improving performance on Burgers' and SWE), their structural reliance on static knot allocation exposes a critical vulnerability when confronted with highly chaotic, unaligned spatial heterogeneity. This is evident in the 2D Diff-React task: the multi-scale Turing patterns overwhelm KAN's fixed grid resolution, causing its performance to saturate and even marginally underperform the MLP ($1.98\times10^{-1}$ vs. $1.97\times10^{-1}$).

In contrast, RBN treats the continuous PDE field as a dynamic composition of localized basis functions rather than relying on static weights or fixed knots. By shifting its composing probabilities based on input coordinates, RBN achieves highly adaptive spatial decoupling. It accurately activates step-like basis profiles precisely at the shockwave edges of Burgers' equation, while flexibly deploying high-frequency oscillatory bases to resolve the complex spatial domains of the Diff-React system (slashing the RMSE to $1.34\times10^{-1}$). This empirical evidence confirms that RBN provides a superior, parameter-efficient foundational primitive for modeling complex physical manifolds.

\subsection{Comparison with Weight-Shared Recursive Models}
\label{sec:app:recursive_baseline}
To isolate the contribution of dynamic functional synthesis from recursive parameter sharing, we compare RBN with two weight-shared recursive baselines on the Octagon Benchmark: a standard RNN \citep{sherstinsky2020fundamentals} and a Universal Transformer with Adaptive Computation Time (UT-ACT) \citep{dehghaniuniversal,graves2016adaptive}. The RNN comparison evaluates RBN against conventional fixed-depth recursive weight sharing, whereas the UT-ACT comparison further controls for adaptive computation. We equip RBN with the same ACT mechanism (RBN-ACT, as illustrated in App.\ref{sec:app:halting}), enabling the effect of dynamic functional synthesis to be examined separately from the halting strategy. All methods follow the same Octagon evaluation protocol, while their parameter counts and computational costs are reported explicitly in Tab.\ref{tab:recursive_baseline}.
\begin{table}[!t]
    \centering
    \small
    \begin{tabular}{lcccc}
        \Xhline{1pt}
        \textbf{Method}
        & \textbf{Max Depth}
        & \textbf{FLOPs}
        & \textbf{Param.}
        & \textbf{RMSE} 
        \\
        \hline
        RNN
        & 2
        & 0.2629
        & 0.1984
        & 0.4056
        \\
        RBN
        & 2
        & 0.1372
        & 0.0757
        & 0.2929 
        \\
        UT-ACT
        & 2
        & 0.2641
        & 0.1654
        & 0.3525 
        \\
        RBN-ACT
        & 2
        & 0.2029
        & 0.1097
        & \textbf{0.2916} 
        \\
        \hline
        RNN
        & 4
        & 0.5302
        & 0.1984
        & 0.3801
        \\
        RBN
        & 4
        & 0.2744
        & 0.0743
        & 0.2519 
        \\
        UT-ACT
        & 4
        & 0.5277
        & 0.1654
        & 0.3244 
        \\
        RBN-ACT
        & 4
        & 0.3979
        & 0.1097
        & \textbf{0.2232} 
        \\
        \hline
        RNN
        & 12
        & 1.5890
        & 0.1984
        & 0.3840
        \\
        RBN
        & 12
        & 0.8230
        & 0.0743
        & 0.2732 
        \\
        UT-ACT
        & 12
        & 0.9233
        & 0.1654
        & 0.3232 
        \\
        RBN-ACT
        & 12
        & 0.6483
        & 0.1097
        & \textbf{0.2549} 
        \\
        \Xhline{1pt}
    \end{tabular}
    \caption{\textbf{Comparison with weight-shared recursive baselines on the Octagon Benchmark.} RNN provides a conventional fixed-depth recursive weight-sharing baseline, while Universal Transformer (UT) with Adaptive Computation Time (ACT) provides a shared-parameter adaptive-depth baseline. RBN-ACT applies the same adaptive halting mechanism to RBN. For fixed-depth RNN and RBN, ``Max Depth'' denotes the executed recursive depth. For ACT variants, it denotes the maximum allowed recursive depth. Lower RMSE is better.}
    \label{tab:recursive_baseline}
\end{table}

\textbf{Comparison with Recursive Weight Sharing.} Across all evaluated depths, RBN achieves lower RMSE than the RNN while using fewer parameters and FLOPs. For example, at $L=4$, RBN reduces the RMSE from $0.3801$ to $0.2519$, while requiring $0.0743$M parameters compared with $0.1984$M for the RNN. A similar trend holds at $L=2$ and $L=12$. These results show that the advantage of RBN cannot be attributed to recursive parameter sharing alone. Instead, dynamically composing the shared basis dictionary allows the recursively shared cell to instantiate different functional transformations across depth.

\textbf{Comparison under Adaptive Computation.} Under adaptive computation, RBN-ACT outperforms UT-ACT across all evaluated maximum depths. Since both methods employ shared recursive parameters and ACT-based depth control, the remaining advantage of RBN-ACT stems from its ability to synthesize heterogeneous functional transformations across recursive steps through input-conditioned basis composition. Meanwhile, the computational benefit of RBN-ACT depends on the maximum recursive depth. At $L_{\max}=4$, RBN-ACT improves RMSE from 0.2519 to 0.2232, but incurs higher FLOPs (0.3979M vs. 0.2744M). This is because adaptive halting provides limited depth reduction in this shallow setting (the average executed depth is 3.89), while the additional computation associated with ACT outweighs the savings. In contrast, at $L_{\max}=12$, adaptive halting reduces FLOPs from 0.8230M to 0.6483M, demonstrating greater computational benefits when more recursive steps can be avoided.

\subsection{Dense vs. Sparse Composition} \label{sec:app:sparse_eval}
\begin{figure}[!t]
\centering
    \includegraphics[width=0.45\columnwidth]{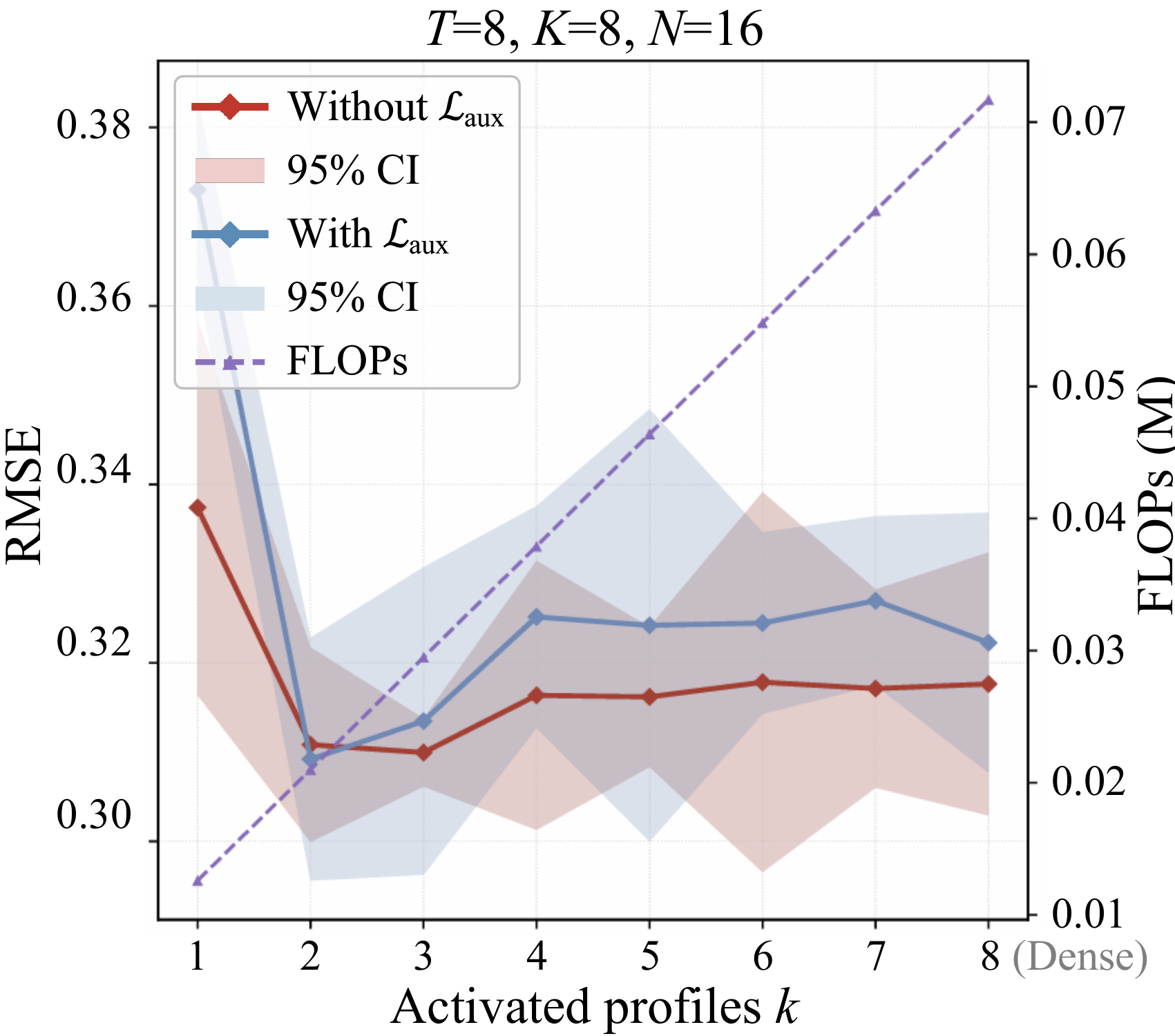}
    \caption{\textbf{Ablation of Sparse Composition.} The left axis shows RMSE (with 95\% CI) for models trained with and without auxiliary load-balancing loss ($\mathcal{L}_{\text{aux}}$) \citep{fedus2022switch}. The right axis illustrates FLOPs (M). Optimal performance is achieved at $k=2$, reducing FLOPs by $\sim 70\%$ compared to dense composition ($k=8$) and improving performance.}
    \label{fig:ablation_sparse}
\end{figure}

Given the structural resemblance between the Dynamic Composer and the gating mechanisms in MoE \citep{fedus2022switch}, a scientific question arises: how does sparsity affect the functional synthesis capacity and the computational cost? To explore this, we vary the number of activated profiles (top-$k$) per unrolling step as described in App.\ref{sec:app:sparse} from $k=1$ to $k=8$ (dense composition) with 5 rounds. Additionally, we investigate whether the auxiliary load-balancing loss ($\mathcal{L}_{\text{aux}}$), which is essential in MoE architectures, is beneficial in our RBN. As shown in Fig.\ref{fig:ablation_sparse}, the sparsity method in MoEs is able to be seamlessly integrated into RBNs as an effective efficiency patch. There are two important observations:

\textbf{1)} \textit{Effective FLOP Reduction via top-$k$:} By simply adopting top-$k$ routing, the computational cost scales down linearly. We observe that dense composition ($k=8$) is suboptimal due to the accumulation of composition noise, which also exists in MoEs \citep{shazeer2017outrageously,fedus2022switch}. A sparse setting of $k=2$ or $3$ emerges as a sweet spot. At $k=2$, the model not only reduces FLOPs by approximately $70\%$ compared to the dense baseline but also achieves its lowest RMSE. This validates that RBN can leverage established sparsity techniques for practical deployment.

\textbf{2)} \textit{Incompatibility of Uniform Load Balancing $\mathcal{L}_{\text{aux}}$.}  In standard MoE paradigms, enforcing uniform utilization is mandatory to prevent expert collapse. However, when applied to our continuous basis synthesis, enforcing $\mathcal{L}_{\text{aux}}$ degrades approximation fidelity compared to unconstrained routing. This shows a fundamental difference in basis-based functional synthesis that for complex topological mapping, allowing basis profiles to freely specialize and dominate distinct local features (e.g., high-frequency transients or smooth backgrounds) is mathematically more favorable than forced uniform activation \citep{tancik2020fourier}.
\noindent

These exploratory findings elegantly resolve the trade-off between computational complexity and representational capacity. While top-$k$ sparsity is a standard MoE technique, its unconstrained integration into RBN provides a definitive practical solution. By adopting a Top-$2$ routing patch without artificial load balancing, it can improve computational efficiency, slashing the FLOPs overhead by approximately 70\%, while preserving the network's compositional expressivity ($\mathcal{O}(K^T)$). 

\subsection{With vs. Without Residual Stream} 
\begin{figure}[!t]
    \centering
    \includegraphics[width=0.7\linewidth]{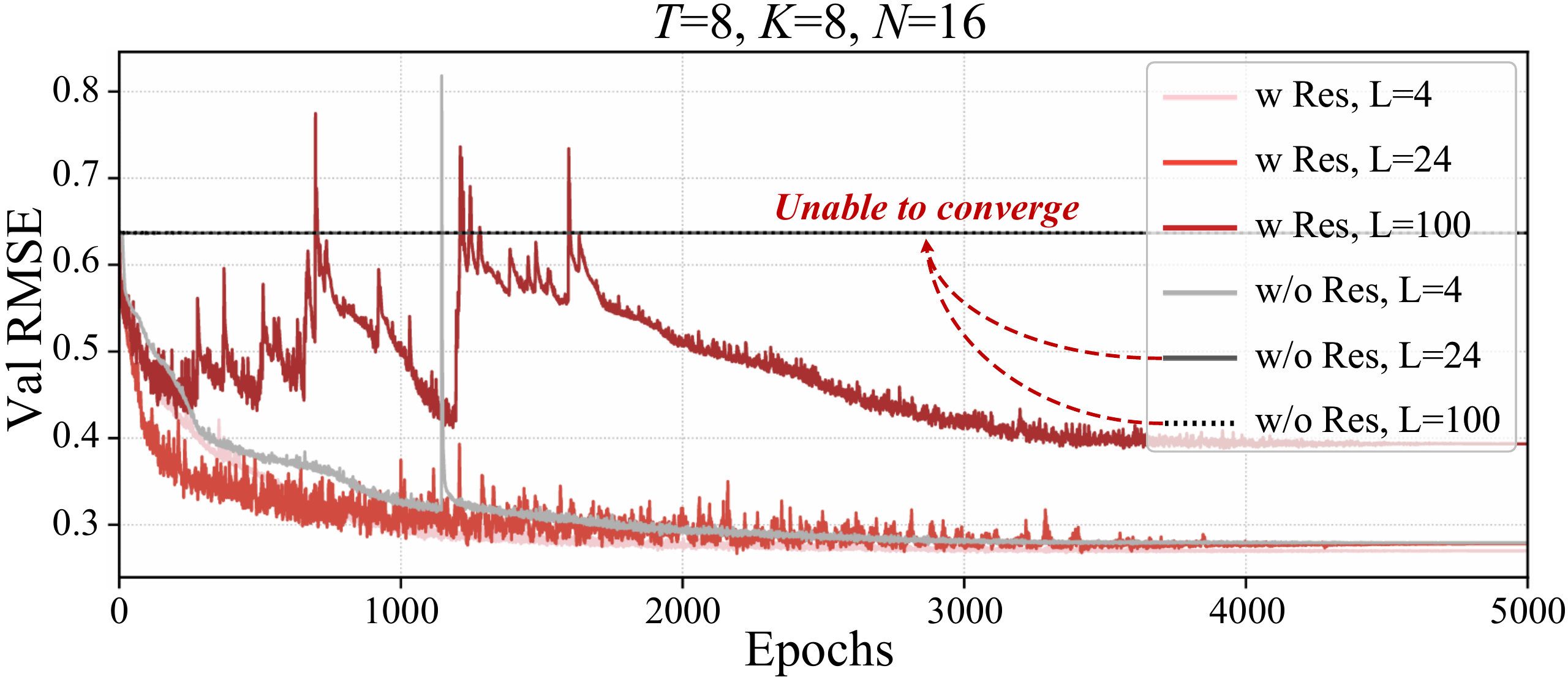}
    \caption{\textbf{Ablation of Residual Stream.} Validation RMSE trajectories over $5,000$ epochs for RBNs with (red lines) and without (grey lines) residual connections across varying functional depths ($L \in \{4, 24, 100\}$). While shallow networks ($L=4$) converge reliably in both settings, removing the residual stream causes catastrophic optimization collapse (``Unable to converge'') at extended depths ($L=24, L= 100$). Integrating the residual stream ensures robust forward stability and enables convergence even at extreme unrolling ($L=100$). However, the observable performance degradation at $L=100$ relative to $L=4$ reinforces the necessity of elastic computation to avoid the accumulating variance of excessively deep recursive chains.}    \label{fig:app:res_ablation}
\end{figure}
A core objective of our RBNs is to enable parameter-free depth scaling, conceptually allowing for infinite functional unrolling. However, recursively applying pure nonlinear transformations exposes the network to the degradation problem and vanishing/exploding gradients commonly observed in ultra-deep or recurrent architectures \citep{he2016deep, pascanu2013difficulty}. As shown in Fig.\ref{fig:app:res_ablation}, to evaluate the structural necessity of the residual stream formulation (Eq.\ref{equ:rbn}), we analyze the validation RMSE convergence across varying functional depths ($L \in \{4, 24, 100\}$) for models with and without the residual connection. To observe the convergence behavior in greater depth, we extended the training to $5,000$ epochs.

\textbf{1)} \textit{Value of the Residual Stream for Depth Unrolling.} While the non-residual variant converges at a shallow depth ($L=4$), it suffers from catastrophic optimization collapse at extended depths. For $L=24$ and extreme unrolling at $L=100$, the network without the residual stream fails to converge, exhibiting stagnant and severely degraded error trajectories. This empirical observation aligns with the degradation phenomenon identified in classic deep networks \citep{he2016deep}. Integrating the residual stream resolves this optimization bottleneck. Even under the extreme recursive depth of $L=100$, the residual-equipped RBN avoids complete collapse, overcoming initial training turbulence to achieve optimization convergence. 

\textbf{2)} \textit{Performance Degradation at Extreme Depths.} We observe that while the residual stream enables forward stability for convergence, it does not immunize the network against performance degradation at extreme depths. As observed, the final converged RMSE of the $L=100$ model is notably higher than that of its shallower $L=4$ counterpart. This progressive degradation is a natural consequence of accumulating variance and the heightened optimization complexity inherent to excessive depth, as discovered in ResNet \citep{he2016deep}. This limitation reinforces the necessity of elastic computation. Rather than blindly unrolling to infinite depths, practitioners must allocate the optimal functional depth to maximize both computational efficiency and representation accuracy.


\subsection{With vs. Without Layer Embedding}
\begin{figure}[h]
\centering
    \includegraphics[width=0.45\columnwidth]{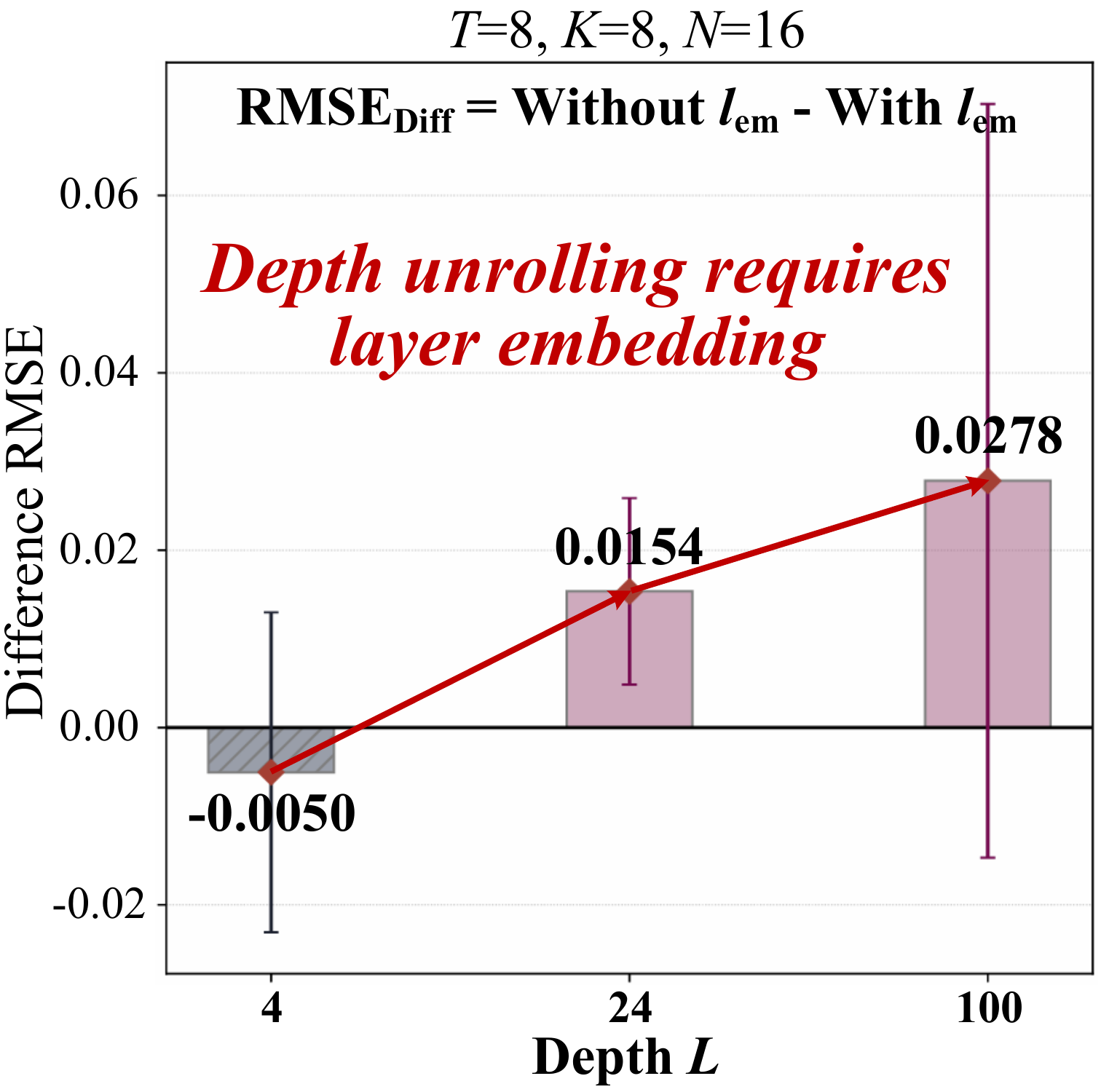}
    \caption{\textbf{Ablation of Layer Embedding ($l_{\text{em}}$).} A positive value indicates that incorporating $l_{\text{em}}$ reduces the overall approximation error. While the layer embedding exhibits a negligible, slightly negative impact at shallow unrolling ($L=4$), its performance gain amplifies as depth increases ($L=24$ and $100$). Error bars represent the 95\% CI across 5 independent runs.}
    \label{fig:layer_embedding_ablation}
\end{figure}

To evaluate the necessity of the layer embedding ($l_{\text{em}}$) in our RBN, we conduct an ablation study scaling the unrolling depth $L \in \{4, 24, 100\}$ for the RBNs with and without the layer embedding across 5 independent random seeds. As shown in Fig.\ref{fig:layer_embedding_ablation}, we visualize the Difference RMSE $\text{RMSE}_{\text{Diff}}=\text{RMSE}_{\text{w/o } l_{\text{em}}} - \text{RMSE}_{\text{w } l_{\text{em}}}$. Under this metric, a positive value indicates that adding layer embedding improves performance (i.e., lowers the error). 

The results reveal a depth-dependent behavioral shift: \textbf{1)} \textit{Shallow Unrolling ($L=4$): Marginal to No Benefit.} At a shallow unrolling depth, the model performance is roughly equivalent regardless of the presence of layer embedding. In fact, removing $l_{\text{em}}$ yields a negligible improvement ($\text{RMSE}_{\text{Diff}} = -0.0050$). This occurs because, for very short recurrent sequences, the hidden states themselves retain sufficient capacity to implicitly encode the current unrolling step. Adding a layer embedding causes slight parameter overhead and optimization noise, which may marginally interfere with the fitting of simple, shallow trajectories. \textbf{2)} \textit{Deep Unrolling ($L \ge 24$): Benefits of Layer Embedding.} As the unrolling depth increases, the performance gain from layer embedding becomes strikingly prominent. At $L=24$, incorporating $l_{\mathrm{em}}$ reduces the RMSE by an average of $0.0154$. At $L=100$, the mean reduction increases to $0.0278$, although the 95\% confidence interval includes zero, indicating greater uncertainty at extreme depths.

The justification for this phenomenon lies in the state confusion inherent to recursive architectures \citep{dehghaniuniversal}. Without positional awareness ($l_{\text{em}}$), the Dynamic Composer must rely on the intermediate feature representations to determine its routing state $\mathbf{S}^l$. At massive depths (e.g., $L=100$), the features will undergo homogenization, leaving the composer unable to distinguish whether it is operating at the early stages of functional synthesis or the late stages of residual refinement. The layer embedding enables the Dynamic Composer to execute depth-aware composing strategies, thereby preventing the unrolled optimization from collapsing and unlocking the potential of progressive functional synthesis.

\subsection{Expert- vs. Basis-Level Routing}
\label{sec:app:moekan}
To compare the benefit of basis composition with the KAN-based composition, we compare RBN with the MoE with KAN experts (MoEKAN). In MoEKAN, each expert is a KAN layer that jointly determines all $T$ basis coefficients, causing expert-level routing, whereas RBN composes coefficients for each basis, constructing our basis-level routing. Therefore, the MoEKAN is a restricted case of our RBN with coarser-grained routing. With $K$ candidate profiles and $T$ basis functions, this increases the number of potential Top-1 routing configurations from $K$ to $K^T$.

\begin{table}[t]
\centering
\small
\begin{tabular}{ccccccc}
\Xhline{1pt}
& \multicolumn{3}{c}{\textbf{MoEKAN}} & \multicolumn{3}{c}{\textbf{Our RBN}} \\
\hhline{~------}
\textbf{Depth} $L$ & \textbf{FLOPs} & \textbf{Params.} & \textbf{RMSE} & \textbf{FLOPs} & \textbf{Params.} & \textbf{RMSE} \\
\hline
2  & 0.1978 & 0.3940 & 0.2374 & 0.2091 & 0.3996 & \textbf{0.2265} \\
2  & 3.1506 & 6.2945 & 0.2295 & 3.1956 & 6.3171 & \textbf{0.2129} \\
\hline
4  & 0.3955 & 0.3940 & 0.2351 & 0.4180 & 0.3996 & \textbf{0.2257} \\
4  & 6.3004 & 6.2945 & 0.2338 & 6.3905 & 6.3171 & \textbf{0.2246} \\
\hline
12 & 1.1860 & 0.3940 & 0.3135 & 1.2536 & 0.3996 & \textbf{0.2617} \\
12 & 18.8997 & 6.2945 & 0.2420 & 19.1700 & 6.3171 & \textbf{0.2335} \\
\Xhline{1pt}
\end{tabular}
\caption{Comparison between MoEKAN and RBN on the Octagon Benchmark under comparable parameter and computational budgets. Both models use the same B-spline bases ($T=7$), $K=8$ candidate profiles or experts, Top-2 routing, and recursive unrolling. FLOPs and parameters are reported in millions (M). Lower RMSE is better.}
\label{tab:moekan_comparison}
\end{table}

Both models employ identical B-spline bases ($T=7$), $K=8$ candidate profiles or experts, Top-2 routing, and recursive unrolling. As shown in Tab.~\ref{tab:moekan_comparison}, RBN consistently achieves lower RMSE across all evaluated depths and model capacities. At $L=12$, RBN reduces RMSE from 0.3135 to 0.2617 (16.5\%) under the smaller parameter budget. These results indicate that finer-grained basis-level routing enables more flexible functional composition, leading to improved fitting accuracy compared with expert-level routing.

\subsection{Dictionary-Based vs. Direct Coefficient Prediction}
\label{sec:app:dictionary_necessity}
To investigate the necessity of the shared dictionary $\mathbf{W}$, we compare RBN with a direct coefficient prediction variant following HyperNetworks \cite{ha2017hypernetworks}, termed HyperKAN, which directly regresses B-spline coefficients at each recursive step. Instead, RBN separates coefficient learning from dynamic composition: the shared dictionary $\mathbf{W}$ learns reusable coefficient profiles, while the Dynamic Composer predicts softmax-normalized combination weights. This transforms unconstrained coefficient prediction into structured composition over learned profiles, alleviating optimization difficulties across recursive steps and model scaling.

\begin{table}[t]
\centering
\small
\begin{tabular}{cccccc}
\Xhline{1pt}
\multicolumn{3}{c}{Our RBN} & \multicolumn{3}{c}{HyperKAN} \\
FLOPs & Params. & RMSE & FLOPs & Params. & RMSE \\
\hline
0.0635   & 0.0063  & \textbf{0.4025} & 0.0656   & 0.0049  & 0.4084 \\
0.2184   & 0.0208  & \textbf{0.3148} & 0.2231   & 0.0166  & 0.3768 \\
0.8230   & 0.0743  & \textbf{0.2732} & 0.8207   & 0.0610  & 0.3558 \\
3.2120   & 0.2795  & \textbf{0.2357} & 3.2757   & 0.2432  & 0.5903 \\
12.7085  & 1.0832  & \textbf{0.2392} & 13.0907  & 0.9713  & 0.5773 \\
50.5759  & 4.2635  & \textbf{0.2474} & 52.3406  & 3.8825  & 0.5724 \\
201.8081 & 16.9155 & \textbf{0.2279} & 209.3204 & 15.5249 & 10.2566 \\
\Xhline{1pt}
\end{tabular}
\caption{Scaling comparison between RBN and HyperKAN on the Octagon Benchmark at recursive depth $L=12$. FLOPs and parameters are reported in millions (M). Both models are evaluated under comparable computational budgets. Lower RMSE is better.}
\label{tab:dictionary_necessity}
\end{table}

We evaluate both models with recursive depth $L=12$ under comparable FLOPs on the Octagon Benchmark. As shown in Tab.~\ref{tab:dictionary_necessity}, the two models achieve similar RMSE at small scales (0.4025 vs. 0.4084). However, as model capacity increases, RBN maintains effective approximation, reaching an RMSE of 0.2279, whereas HyperKAN exhibits substantial degradation, reaching 10.2566 at the largest evaluated scale. These results suggest that dictionary-based composition provides a more scalable parameterization for recursive functional synthesis, mitigating the optimization difficulties observed with direct coefficient prediction.

\subsection{Basis Expressivity vs. Basis Composition}
\label{sec:app:vision_kan}
To distinguish basis expressivity from the additional benefits of dynamic functional synthesis, we compare ViR with Vision-KAN, following \citet{chen2024vision}. Vision-KAN replaces the MLP-based FFN in ViT with KAN layers while retaining the self-attention architecture. We evaluate Vision-KAN, ViT-base, and ViR using the same downstream linear-probing protocol as in Sec.~\ref{sec:application}, examining their representation quality under varying computational depths.

\begin{table}[t]
\centering
\small
\begin{tabular}{lccc}
\Xhline{1pt}
\textbf{Networks} & \textbf{FLOPs (G)}
& \textbf{IN-100 (Acc1)} & \textbf{CIFAR-100 (Acc1)} \\
\hline
Vision-KAN (blk$\times$1)   & 1.63  & 18.40 & 23.80 \\
Vision-KAN (blk$\times$2)   & 3.14  & 28.80 & 32.40 \\
Vision-KAN (blk all)       & 16.75 & 36.04 & 37.18 \\
\hline
ViT-base (blk$\times$1)     & 1.51  & 10.76 & 15.52 \\
ViT-base (blk$\times$2)     & 2.91  & 21.54 & 23.13 \\
ViT-base (blk all)         & 16.87 & 45.14 & 42.25 \\
\hline
Our ViR ($L=1$)            & 2.07  & \textbf{26.88} & \textbf{32.63} \\
Our ViR ($L=2$)            & 4.02  & \textbf{34.48} & \textbf{42.43} \\
Our ViR ($L=8$)            & 15.74 & \textbf{47.54} & \textbf{48.19} \\
\Xhline{1pt}
\end{tabular}
\caption{\textbf{Basis Expressivity vs. Basis Composition.} Linear-probing Top-1 accuracy (\%) on IN-100 and CIFAR-100. Vision-KAN and ViT-base are evaluated under block truncation, while ViR adjusts recursive unrolling depth with shared parameters. FLOPs are reported in billions (G). Higher accuracy is better.}
\label{tab:vision_kan}
\end{table}

As shown in Tab.~\ref{tab:vision_kan}, Vision-KAN exhibits stronger representation retention than ViT-base under block truncation. With only one block, Vision-KAN achieves 1.71$\times$ and 1.53$\times$ the accuracy of ViT-base on IN-100 and CIFAR-100. This indicates that the structured nonlinear representations of B-spline bases provide a useful inductive bias, preserving more expressive features under reduced network depth. However, at full depth, Vision-KAN underperforms ViT-base on both IN-100 (36.04\% vs. 45.14\%) and CIFAR-100 (37.18\% vs. 42.25\%). This contrast shows a limitation of static basis parameterization: B-spline bases have fixed coefficients, lacking the flexibility of dynamically composing heterogeneous functional transformations.

\begin{figure}[!b]
    \centering
    \includegraphics[width=0.77\linewidth]{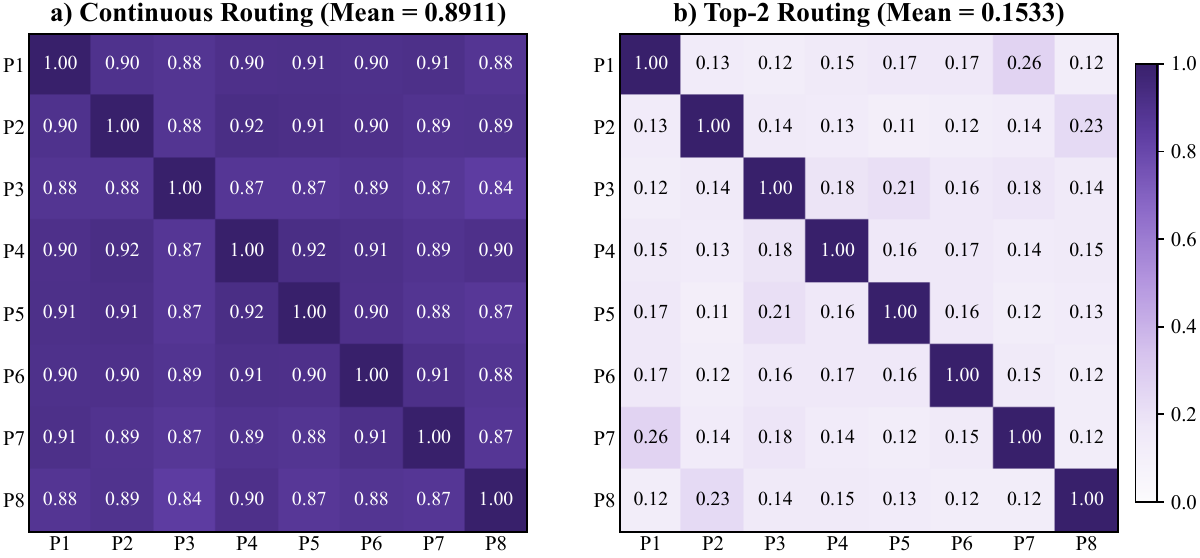}
    \caption{Pairwise Pearson correlations among the learned coefficient profiles. a) Continuous Routing yields highly correlated profiles, whereas b) Top-2 Routing produces weaker correlations, indicating that routing sparsity is associated with more differentiated coefficient representations.}
    \label{fig:dictionary_correlation}
\end{figure}
In contrast, ViR extends basis expressivity through composition of shared coefficient profiles, synthesizing heterogeneous functional transformations across recursive steps. At full depth, ViR achieves 47.54\% and 48.19\% accuracy on IN-100 and CIFAR-100, outperforming both Vision-KAN and ViT-base with fewer FLOPs (15.74G vs. 16.75G and 16.87G). ViR also maintains strong representations at shallow unrolling depths. These results illustrate that dynamic basis composition complements the nonlinear expressivity of B-splines by enabling more flexible and diverse functional transformations, improving representation quality across different computational depths.

\subsection{Correlation Analysis of Dictionary Profiles}
\label{sec:app:profile_correlation}
To investigate the relationships among the learned dictionary profiles, we analyze their pairwise Pearson correlations under two routing strategies: Continuous Routing and Top-2 Routing. Specifically, we consider $K=8$ dictionary profiles, each represented by its coefficient vector in the shared dictionary $W$. We flatten these vectors and compute the Pearson correlation between each pair of profiles, measuring the similarity of their learned coefficient patterns.

As shown in Fig.~\ref{fig:dictionary_correlation}, the two routing strategies exhibit markedly different correlation structures. Continuous Routing produces strongly correlated dictionary profiles, with a mean pairwise correlation of $\rho=0.8911$. In contrast, Top-2 Routing yields substantially weaker correlations, with a mean of $\rho=0.1533$. This illustrates that sparse routing is associated with more differentiated coefficient representations within the shared dictionary. One explanation lies in the optimization behavior of the routing mechanisms. Under Continuous Routing, all candidate profiles participate in functional composition and receive shared optimization signals, encouraging co-adaptation and similar coefficient patterns. In contrast, Top-2 Routing selectively activates a subset of profiles, reducing shared updates and allowing individual profiles to develop more distinct coefficient representations. These observations suggest that routing sparsity can influence not only the selection of dictionary profiles during inference but also the structure of the learned dictionary itself.

\subsection{Empirical Utilization of Compositional Space}
\label{sec:app:routing_utilization}
We empirically investigate how much of the theoretical compositional space $K^T$ is utilized during inference. Specifically, we evaluate a trained RBN with $K=8$ dictionary profiles and $T=12$ basis functions on the Octagon Benchmark. We record Top-1 routing configurations across 25 million inputs and 12 recursive steps, yielding 300 million routing decisions.
\begin{figure}[t]
    \centering
    \includegraphics[width=0.77\linewidth]{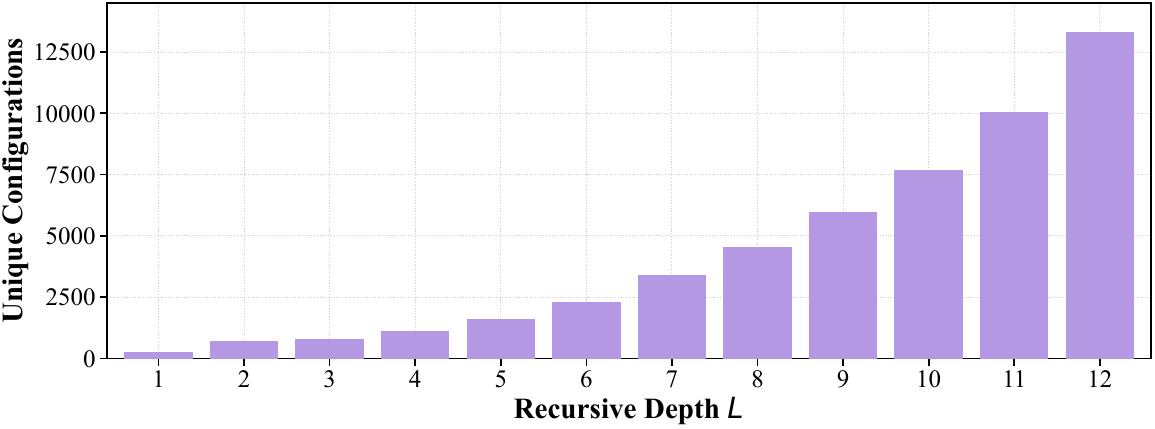}
    \caption{Number of routing configurations observed at each recursive step. The number of unique configurations increases with recursive depth, indicating increasingly diverse basis composition.}
    \label{fig:routing_utilization}
\end{figure}

Among the $K^T=68,719,476,736$ theoretically possible configurations, 23,224 distinct configurations are observed (0.0000338\% coverage). As shown in Fig.~\ref{fig:routing_utilization}, the number of unique configurations per step increases from 278 to 13,299 (47.8$\times$). Moreover, the five most frequent configurations account for only 9.00\% of routing decisions. These results demonstrate that RBN utilizes a sparse yet diverse subset of its theoretical compositional space, with increasingly varied basis compositions across recursive depth.

\section{Interpretability of RBNs}
\label{sec:app:interpretability}
While standard DNNs (e.g., dense MLPs) operate as opaque black boxes, basis-based models like KANs \citep{liukan} have pioneered a ``white-box'' approach by replacing weights with visualizable spline functions \citep{du2019techniques}. Our RBNs inherit this interpretability from KANs, but elevate it from a static, layer-wise mapping to a dynamic recursive process. By operationalizing functional synthesis, RBNs enable two dimensions of transparency: \textbf{1)} \textit{Functional Interpretability} (what functional transformations are learned) and \textbf{2)} \textit{Depth Interpretability} (how these transformations are assembled across steps).

\subsection{Functional Interpretability: Exploring the Compositional Space} \label{sec:app:Inter1}
Inheriting the transparent nature of KANs, the structural basis functions $\phi_t(\cdot)$ in RBN are visualizable. Groundbreakingly, RBN departs from static function approximation by decoupling the dictionary $\mathbf{W}$ from fixed instantiated layers. Instead, the Dynamic Composer predicts independent routing states $s^l_{k,t}$ for each basis $t$. This means the network does not hold static functions, while it provides a dynamic composition mechanism that unlocks an exponentially large compositional space. For any given input at depth $l$, the synthesized 1D function can be extracted:
\begin{equation}
    f_{\mathrm{syn}}(x) = \sum_{t=1}^T c_{l,t} \phi_t(x) = \sum_{t=1}^T \left( \sum_{k=1}^K w_{k,t} s^l_{k,t} \right) \phi_t(x).
\end{equation}
To validate the expressivity of this white-box synthesis, we extract the finalized dictionary $\mathbf{W} \in \mathbb{R}^{K \times T}$ after training on the Octagon Benchmark. To simulate the Dynamic Composer's response to different input contexts, we inject distinct, randomly sampled compositional states $\mathbf{S}$. We then plot the resulting dynamically assembled functions $f_{\mathrm{syn}}(x)$.

\begin{figure}[!t]
    \centering
    \includegraphics[width=\linewidth]{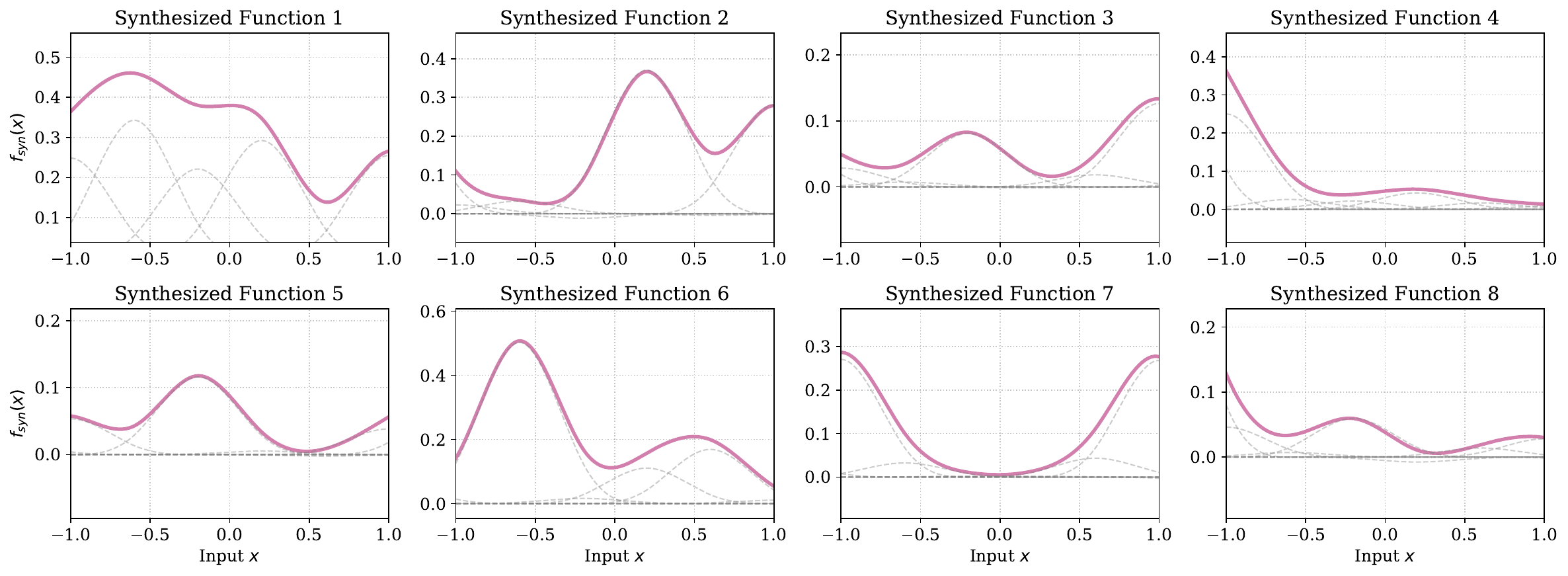}
    \caption{\textbf{Visualization of the Compositional Space.} Eight 1D functional profiles dynamically synthesized from the same trained basis dictionary $\mathbf{W}$. The solid pink lines depict the final assembled functions $f_{\mathrm{syn}}(x)$, while the gray dashed lines show the underlying scaled B-spline bases ($c_t \phi_t(x)$). By varying the compositional states $\mathbf{S}$ while keeping the trained dictionary $\mathbf{W}$ fixed, the same parameter reservoir can synthesize both high-frequency oscillatory profiles (e.g., Functions 3 and 6) and smooth, low-frequency envelopes (e.g., Functions 4 and 7), illustrating the functional diversity accessible through composition over a shared dictionary.}   
    \label{fig:app:basis_vis}
\end{figure}

As shown in Fig.~\ref{fig:app:basis_vis}, the same trained dictionary parameters $\mathbf{W}$ can be recomposed into substantially different 1D nonlinear profiles through different compositional states $\mathbf{S}$. The solid curves represent the synthesized functions, while the dashed curves reveal their underlying weighted B-spline components ($c_{l,t}\phi_t(x)$). We observe a broad repertoire of functional behaviors, ranging from high-frequency oscillatory profiles to smooth decaying and low-frequency envelopes. This controlled visualization demonstrates that functional diversity can arise from composition over a fixed parameter reservoir, without introducing additional transformation parameters.

A property of RBN is its adherence to the Kolmogorov-Arnold representation theorem \citep{kolmogorov1963representation} that decomposes complex topologies into univariate operations. Even though the Octagon Benchmark presents a highly heterogeneous 2D input space, the RBN operates via element-wise 1D projections. The transparent superposition in Fig.\ref{fig:app:basis_vis} confirms that RBN solves complex multi-dimensional topologies not by memorizing opaque multidimensional manifolds, but by dynamically synthesizing suitable functions. This visualization illustrates the compositional mechanism underlying transformation-level heterogeneity: although the basis dictionary $\mathbf{W}$ remains fixed, different compositional states can synthesize substantially different functional transformations without introducing additional transformation parameters.

\subsection{Depth Interpretability: Extraction of Functional Morphing} \label{sec:app:Inter2}
Beyond the static functional interpretability of KANs, RBN provides transparency into the evolution of the model's functional depth. In standard MLPs, tracking feature evolution across layers involves interpreting opaque, high-dimensional weight matrices. In contrast, because the compositional states $\mathbf{S}^l \in \mathbb{R}^{K \times T}$ dictate the routing probabilities at each recursive step, we are able to reconstruct the exact mathematical operations applied at any depth. By combining these routing states with the shared basis dictionary, we project the opaque concept of ``layer depth'' into a human-readable morphing of 1D functional curves. 

To demonstrate this white-box property, Fig.\ref{fig:app:routing_traj} extracts the dynamically synthesized functions $f_{\mathrm{syn}}^l(x)$ and their underlying weighted basis components across unrolling steps $l \in \{1, \dots, 4\}$. We track inputs originating from four distinct regions of the Octagon benchmark ($\mathcal{R}_1, \mathcal{R}_6, \mathcal{R}_4$, and $\mathcal{R}_8$). These trajectories provide direct evidence for transformation-level heterogeneity: although the basis dictionary and RBN cell are shared across recursive steps, the evolving compositional states $\mathbf{S}^l$ instantiate distinct functional transformations $f_{\mathrm{syn}}^l$. The resulting functional trajectories further reveal two complementary behaviors:

\begin{figure}[t]
    \centering
    \includegraphics[width=\linewidth]{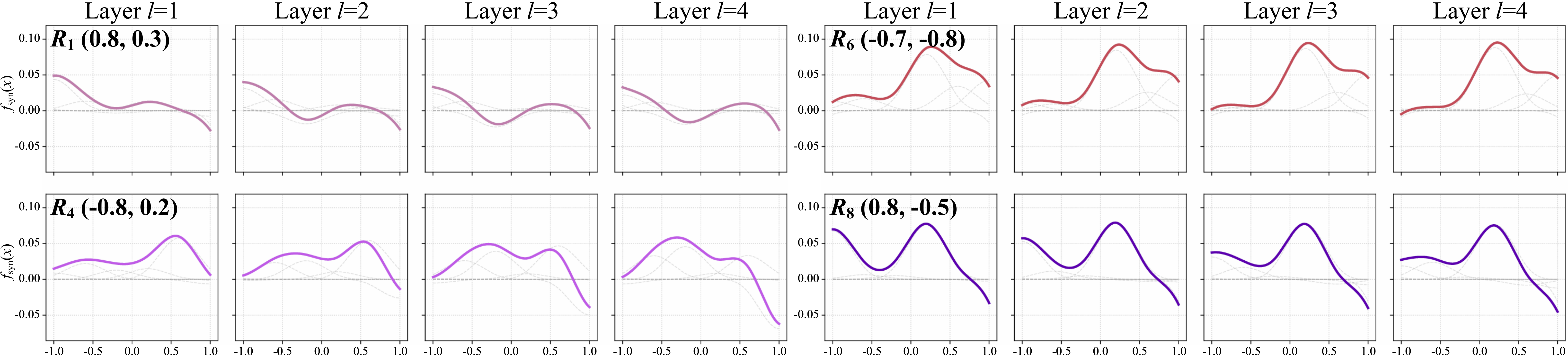}
    \caption{\textbf{Visualization of Functional Morphing.} By extracting the dynamic routing probabilities at each recursive layer $l$ and combining them with the shared basis dictionary, we reconstruct the functions synthesized by the network for four distinct topological regions. The gray dashed lines reveal the underlying weighted B-spline components, while the solid colored curves represent the final composed function $f_{\mathrm{syn}}^l(x)$. This layer-wise tracking demonstrates two key properties of RBNs: 1) \textit{Adaptivity}, where the model dynamically constructs completely different geometric profiles based on the input; and 2) \textit{Progressivity}, where the macroscopic shape is established in early layers ($l \le 2$) and refined via residual fine-tuning in later layers ($l \ge 3$).}
    \label{fig:app:routing_traj}
\end{figure}

\textbf{Adaptive Functional Synthesis for Regions.} Instead of applying a uniform transformation across the entire input space in the existing DNNs \citep{liukan}, the empirical results prove that RBN acts as an adaptive function synthesizer. The visualization shows that the synthesized curves drastically differ depending on the topological region. For high-frequency, complex regions like $\mathcal{R}_1$ and $\mathcal{R}_6$, the Dynamic Composer actively activates oscillatory, multi-peak basis primitives to capture intense local variance. Conversely, for the smooth polynomial region $\mathcal{R}_8$, the network synthesizes a stable, low-frequency geometric envelope. This demonstrates that RBN decouples spatial reasoning, composing functionally appropriate mathematical operations based on the local structural demands of the input. This step-by-step tracking shows that recursive depth in RBN is not merely the repeated application of a fixed functional mapping. Instead, the shared parameter reservoir is progressively recomposed into different transformations across steps, providing an interpretable realization of the functional heterogeneity enabled by dynamic functional synthesis.

\textbf{Progressive Residual Refinement in Functional Morphing.} By tracing the functions across depth, a step-wise developmental law emerges: a. Early-stage structural establishment. During the initial recursive steps ($l \le 2$), the network focuses on constructing the macroscopic backbone of the function. The gray dashed lines reveal active reorganization of the underlying B-spline primitives to establish the primary peaks and valleys. Notably, for simpler regions like $\mathcal{R}_8$, this optimal geometry is identified and converges almost immediately at $l=1$. b. Late-stage residual fine-tuning. As the depth increases ($l \ge 3$), the global shape of the synthesized functions gradually stabilizes. Instead of drastic morphological shifts, the routing mechanism transitions to fine-tuning the local residual amplitudes (e.g., the slight amplitude adjustments of the secondary peaks in $\mathcal{R}_4$ and $\mathcal{R}_6$ at $l=4$).

This step-by-step functional tracking mathematically proves that RBN dynamically synthesizes its transformations progressively. Rather than blindly applying rigid transformations across redundant layers, RBN iteratively sculpts the required mathematical topography on the fly, validating our elastic computation in a white-box manner.

\subsection{Discussion on the Interpretability of RBNs}
The empirical visualizations presented in the preceding sections highlight two fundamental theoretical advantages of the RBN architecture that extend beyond mere visual transparency. By structurally enforcing 1D functional combinations, RBN redefines model interpretability from two perspectives:

\textbf{Analytic Transparency vs. Post-hoc Approximation.} A major limitation in standard DNNs is that interpretability relies heavily on post-hoc explainer methods (e.g., SHAP, Integrated Gradients, or attention heatmaps) \citep{du2019techniques,lundberg2017unified}. These methods provide only local approximations of feature importance, which are often mathematically flawed, fragile, or inconsistent with the model's true internal logic. In contrast, RBN enables analytic transparency inherited from KANs. Because the network's non-linear operations are formulated as additive compositions of splines weighted by composing probabilities, the exact contribution of any basis function $t$ at any depth $l$ is able to be analytically computed. This ensures that our extracted curves are not heuristic guesses, but the exact mathematical readouts of the network’s localized reasoning process. RBN eliminates the need for external explainers by being inherently self-explanatory.

\textbf{Towards Dynamic Symbolic Discovery.} RBNs preserve and expand upon the symbolic regression capabilities of KANs. Because the network synthesizes 1D curves, the trained basis functions can theoretically be mapped to known mathematical formulas (e.g., sine waves, polynomials, or exponentials). This allows RBN to act as a dynamic equation generator. Instead of fitting a single, static formula to the entire dataset, the network selects and combines these symbolic primitives on the fly. It essentially ``writes'' custom mathematical formulas tailored to different local input regions. This dynamic routing opens exciting possibilities for AI for Science \citep{van2023ai}, where the model could potentially discover and output varying physical laws across different functions or depth states.

\section{Limitations and Future Directions}\label{sec:app:futuredirection}
RBN provides a modular formulation of dynamic functional synthesis whose compositional mechanism is not restricted to a particular basis family or architectural backbone. While the current results demonstrate the potential of this formulation across functional approximation and visual representation learning, several limitations remain in its present implementation and evaluation. Here, we discuss these limitations and outline future directions for improving the systems efficiency, functional primitives, interpretability, and architectural generality of RBNs.

\subsection{Limitations}

\textbf{Hardware Efficiency.} Although RBN decouples functional depth from parameter depth and provides favorable parameter and theoretical FLOP trade-offs, these advantages are challenging to translate into equivalent wall-clock efficiency. As reported in App.\ref{sec:app:complexity}, ViR exhibits lower throughput and higher inference latency than highly optimized dense Transformer operations under comparable computational budgets. This gap reflects an important implementation-level limitation: basis evaluation and dynamic composition are realized through general-purpose deep-learning operators and do not yet benefit from the same degree of hardware and kernel optimization as standard dense GEMM operations \citep{dao2024flashattention}. Furthermore, while recursive parameter sharing keeps the transformation parameter budget independent of $L$, increasing the executed recursive depth still increases the runtime and activation-memory cost during training.

\textbf{Basis Instantiation.} The current RBN architecture is instantiated with a single finite family of localized B-spline \citep{schumaker2007spline} bases defined on a fixed grid. While this provides an effective and interpretable functional parameterization, it also imposes a specific inductive bias on the transformations that can be synthesized efficiently. Functional structures that are less compatible with localized spline primitives, such as those requiring strong global continuity or high-frequency oscillatory variations, may require a substantially denser basis expansion to achieve accurate approximation \citep{tancik2020fourier}. Consequently, the expressivity of dynamic functional synthesis is still constrained by the functional coverage of the underlying basis set.

\subsection{Future Directions}
\textbf{Hardware-Aware Systems Optimization.} The repeated use of a shared basis dictionary provides opportunities for parameter reuse and reduced memory traffic. Future work will investigate fused kernels for basis evaluation and composition, more efficient reuse of shared dictionary parameters, and implementations that reduce kernel-launch and intermediate-memory overhead \citep{dao2024flashattention}. Detailed accelerator profiling will further help characterize arithmetic intensity, Tensor Core utilization, and cache behavior, and determine whether hardware-aware implementations can translate the structural parameter sharing of RBN into improved wall-clock efficiency.

\textbf{Heterogeneous Basis Integration.} The Learnable Basis Dictionary is structurally agnostic to the choice of basis
functions. While our implementation utilizes B-splines for their local support and smoothness properties \citep{schumaker2007spline}, the framework naturally accommodates heterogeneous basis sets as domain-specific inductive biases. For instance, combining Fourier features, which provide a natural representation for high-frequency structure \citep{tancik2020fourier}, with orthogonal polynomial bases \citep{boyd2001chebyshev} could allow the Dynamic Composer to synthesize hybrid functions that combine complementary functional characteristics. Such joint composition may enable RBN to synthesize richer functional structures across different domains. 

\textbf{Basis-Level Interpretability Analysis.} RBN's functional decomposition provides a structured interface for analyzing the transformations synthesized by the model. Beyond the functional visualizations considered in this work, future studies could analyze the Dynamic Composer's routing states $\mathbf{S}$ through causal intervention
\citep{meng2022locating} and feature attribution \citep{sundararajan2017axiomatic}. Such analyses could characterize how
individual basis functions and their compositions contribute to model predictions and how these contributions evolve across recursive depth, providing a more systematic understanding of the learned functional composition process.

\textbf{Broader Architectural Instantiations.} ViR demonstrates that dynamic functional synthesis is able to be incorporated into a Transformer by replacing static channel-mixing transformations with recursively synthesized functions. A natural next step is to investigate whether the same principle generalizes to other architectural families and iterative computational processes. For convolutional models, RBN cells could operate over local receptive fields to combine dynamic functional synthesis with spatial inductive biases \citep{li2021survey}. For diffusion models, the recursive formulation could provide a shared functional parameter reservoir across iterative denoising steps, with timestep conditioning guiding the Dynamic Composer to synthesize step-specific transformations \citep{ho2020denoising}. Evaluating these extensions would help establish the generality of dynamic functional synthesis beyond the settings considered in this work.

\textbf{Cross-Domain Generalization and Configuration.}
While RBN has demonstrated effectiveness in function approximation, physical systems, and visual representation learning, its generalizability across a broader range of domains remains to be systematically investigated. Future work will evaluate how different basis families and configurations affect functional synthesis across diverse tasks and data distributions. Establishing principled guidelines for choosing suitable basis functions and domain-specific configurations remains an important research direction. Such investigations would further clarify the generality and adaptability of dynamic functional synthesis across domains.

\end{document}

%% file: math_commands.tex
\usepackage{amsmath,amsfonts,bm}

\def\eqref#1{equation~\ref{#1}}

\def\1{\bm{1}}

\DeclareMathAlphabet{\mathsfit}{\encodingdefault}{\sfdefault}{m}{sl}
\SetMathAlphabet{\mathsfit}{bold}{\encodingdefault}{\sfdefault}{bx}{n}

